\documentclass[10pt,twocolumn,letterpaper]{article}

\usepackage[pagenumbers]{cvpr} %

\usepackage[T1]{fontenc}

\usepackage{cuted} %

\usepackage{amsmath,amssymb,amsfonts,bm}
\usepackage{booktabs}
\usepackage{colortbl}
\usepackage{multirow}
\usepackage{graphicx}
\usepackage{xspace}

\usepackage{etoc}
\AtBeginDocument{\etocdepthtag.toc{main}}

\definecolor{budgetVanilla}{HTML}{EEEEEE}
\definecolor{budget32}{HTML}{FFF1DC}
\definecolor{budget64}{HTML}{E8F0FC}
\definecolor{budget128}{HTML}{E6F3ED}
\definecolor{budget320}{HTML}{FCECE3}
\definecolor{budget640}{HTML}{EEE9F7}
\newcommand{\tokenbar}[3]{%
  \rowcolor{#2}\multicolumn{#1}{c}{\strut\textit{#3}}\\}

\graphicspath{{fig/}}

\definecolor{cvprblue}{rgb}{0.21,0.49,0.74}
\usepackage[pagebackref,breaklinks,colorlinks,allcolors=cvprblue]{hyperref}

\def\confName{CVPR}
\def\confYear{2027}

\title{VCompactor: Learning Compact Vision Tokens for Frozen VLMs}

\author{%
Yikang Ding\textsuperscript{1*}\quad
Yongsen Mao\textsuperscript{2*}\quad
Zhehan Tan\textsuperscript{3*}\quad
Yudong Liu\textsuperscript{1*}\quad
Hao Jiang\textsuperscript{1}\quad
Huafeng Shi\textsuperscript{1}\\
Xu Yang\textsuperscript{1}\quad
Xiaoqiang Liu\textsuperscript{1}\quad
Guoxin Zhang\textsuperscript{1}\quad
Yuan Liu\textsuperscript{2}\quad
Pengfei Wan\textsuperscript{1}\\[0.35em]
\small \textsuperscript{1}\,KlingAI Research\quad
\textsuperscript{2}\,The Hong Kong University of Science and Technology\,
\small \textsuperscript{3}\,Tsinghua University}

\begin{document}
\maketitle

\begingroup
\preCutedStrip{\vskip -32pt}
\begin{strip}
\centering
\includegraphics[width=\linewidth]{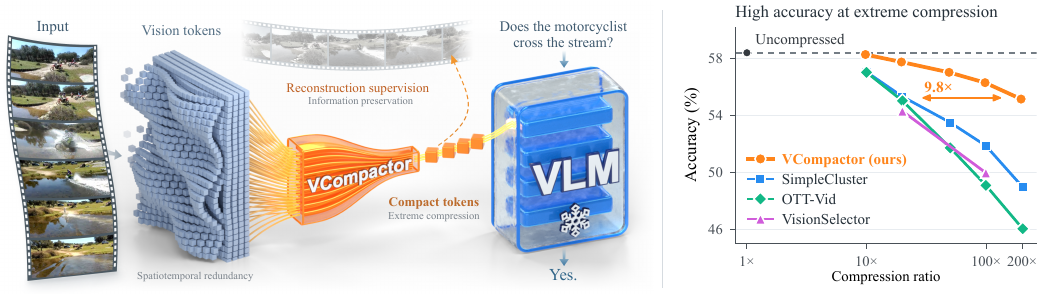}
\captionsetup{hypcap=false}
\captionof{figure}{\textbf{Illustration of VCompactor.} Left: VCompactor learns compact vision tokens that a frozen VLM can interpret. Right: Average accuracy over four video-understanding benchmarks~\cite{li2024mvbench,mangalam2023egoschema,wu2024longvideobench,fu2025videomme} on LLaVA-OneVision-7B~\cite{li2024llavaonevision}. VCompactor substantially outperforms existing methods~\cite{simplecluster2026,visionselector2025,ottvid2026} at the same compression ratios, retaining $96.4\%$ of vanilla accuracy at $98\times$ compression. The arrow highlights $9.8\times$ higher compression than SimpleCluster~\cite{simplecluster2026} at comparable accuracy.}
\label{fig:teaser}
\end{strip}

\endgroup

\begin{abstract}
\hyphenpenalty=5000
\tolerance=1000

Vision-token compression is essential for efficient VLM inference, yet pushing it to extreme budgets creates a fundamental tension: fewer tokens reduce inference cost but may discard fine-grained visual information needed for accurate answers. Visual inputs contain redundancy, and most existing methods exploit it by selecting representative encoder tokens or merging visually similar ones. Under extreme compression, however, these operations remain constrained by the content and granularity of the original tokens, making it difficult to consolidate information distributed across patches and frames. We therefore introduce VCompactor, a learnable compactor that maps dense visual features to a configurable number of compact tokens for a frozen VLM. Rather than deciding which existing tokens to retain, VCompactor learns what each compact token should encode from the VLM's responses to the full visual sequence. To preserve both the visual content and how the frozen VLM uses it, we design three complementary learning objectives: reconstructing the original visual features, aligning the model's layer-wise responses, and matching its final output distributions. VLM weights remain frozen, and the compact tokens directly replace the original vision-token sequence at inference. Across four frozen VLMs and diverse benchmarks, VCompactor consistently outperforms evaluated compression baselines at matched token budgets. On LLaVA-OneVision-7B, it preserves $96.4\%$ of the original accuracy at $\sim100\times$ compression and retains $94.5\%$ at $\sim200\times$. The video-trained compactor also transfers to image understanding without image-specific training. These results show that extreme vision-token compression is not merely about removing redundancy, but about learning compact visual representations that a frozen VLM can read. Our code is available at \url{https://github.com/KlingAIResearch/VCompactor}.
\par
\end{abstract}

\section{Introduction}
\label{sec:intro}

Vision--language models (VLMs) encode images and videos as vision-token sequences, enabling strong multimodal reasoning~\cite{li2024llavaonevision,zhang2024llavavideo,bai2025qwen3vl,glmvteam2025glm45v,zhu2025internvl3,kimiteam2026kimik25} but incurring computational costs that grow with token count. Efficient inference requires condensing visual content into a limited token budget. The redundancy in vision inputs makes token compression a promising route to greater efficiency.

Existing methods primarily compress visual inputs through token selection or feature aggregation. Attention-based selection prioritizes tokens receiving high scores in pretrained attention maps~\cite{chen2024fastv,yang2025visionzip,shen2025fastvid}. Diversity-based selection reduces duplication by retaining distinct features, with or without instruction guidance~\cite{alvar2025divprune,wen2025dart,zhang2025cdpruner}. Learned selectors train additional scoring modules to retain tokens informative for downstream prediction~\cite{sun2025lvpruning,visionselector2025,takezoe2026learnprunerv2}. Merging and clustering aggregate features according to visual similarity and spatiotemporal structure~\cite{shang2025prumerge,flashvid2025,simplecluster2026,ottvid2026}. These approaches effectively reduce visual redundancy. However, tokens with similar visual features can contribute differently to the VLM's predictions. More fundamentally, the information carried by each retained token remains limited by its original vision-encoder representation. Under extreme compression, these methods can lose information distributed across multiple patches and frames, leading to substantial degradation in video-understanding accuracy.

These limitations suggest that visual redundancy should be defined by the downstream VLM reader, not only by the vision encoder. To this end, we learn to synthesize compact representations that integrate information across patches and frames. The key insight is that the pretrained VLM is a natural teacher for learning such representations. Its internal readouts and output predictions on uncompressed inputs provide direct supervision for preserving video-understanding accuracy under extreme compression.

Guided by these insights, we introduce \textbf{VCompactor}, a learnable compactor that encodes original visual features into compact tokens that the frozen VLM can interpret. It achieves compression ratios of roughly $100$--$200\times$ while largely preserving the original model's vision-understanding accuracy.
We design three complementary learning objectives to jointly preserve visual content and the VLM's capabilities.
First, we pretrain the VCompactor by reconstructing the original VLM vision tokens from the compact tokens, providing dense supervision that helps preserve spatial and temporal information under aggressive compression.
Second, we train VCompactor to align the frozen VLM's intermediate responses to compressed visual representations with those obtained from uncompressed inputs.
Third, we supervise the compact tokens using the pretrained VLM's output distributions on uncompressed tokens. Given the same question and visual inputs, we minimize KL divergence between the model's output distributions over the full vocabulary for compressed and uncompressed visual inputs~\cite{fcotvl2025,tbd2026}. Matching this full distribution provides richer supervision than hard answer labels alone.

Experiments on video and image understanding benchmarks with 7B LLaVA backbones (LLaVA-OneVision~\cite{li2024llavaonevision} and LLaVA-Video~\cite{zhang2024llavavideo}) and larger Qwen models with dense (Qwen3.8-27B~\cite{qwenteam2026qwen38}) and mixture-of-experts (Qwen3.6-35B-A3B~\cite{qwenteam2026qwen36}) architectures show that VCompactor achieves substantially higher accuracy than existing methods at matched or higher compression ratios. On LLaVA-OneVision-7B, it preserves $96.4\%$ of the original accuracy at $\sim100\times$ compression and $94.5\%$ at $\sim200\times$. Our main contributions are summarized as follows:
\begin{itemize}
    \item We introduce VCompactor, a learnable vision-token compactor that reorganizes distributed information into a configurable number of compact input tokens for frozen vision--language models.
    \item We directly supervise the compactor with the frozen VLM's responses to uncompressed visual inputs, combining visual reconstruction, layer-wise attention matching, and answer-distribution supervision to preserve both visual content and video understanding.
    \item Extensive experiments demonstrate that VCompactor achieves substantial accuracy improvements under extreme compression across diverse VLM architectures and video-understanding benchmarks, with zero-shot transfer to image understanding.
\end{itemize}

\begin{figure*}[t]
\centering
\includegraphics[width=\textwidth]{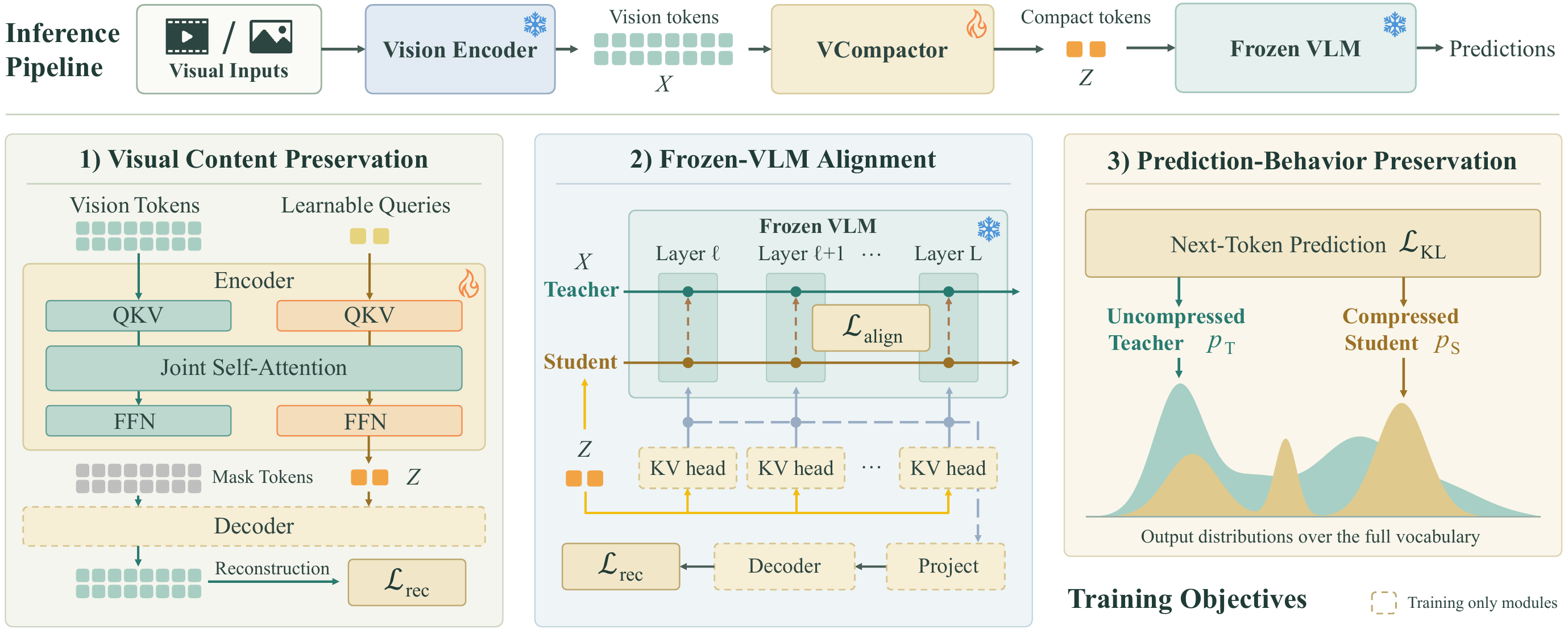}
\vspace{-1.5em}
\caption{\textbf{Overview of the VCompactor framework.} \textbf{Inference pipeline (top):} VCompactor resamples original vision tokens $X$ to compact tokens $Z$ that are fed directly to the frozen VLM in place of $X$. \textbf{Training objectives:} 1) Reconstruction trains a query-based double-stream encoder and a decoder to recover the original visual features. 2) Intermediate alignment matches layer-wise attention responses to original and compact representations. Reconstruction regularization helps retain visual content during alignment. 3) Output-distribution matching aligns next-token distributions over the full vocabulary under the same context.}
\label{fig:method}
\vspace{-1.0em}
\end{figure*}

\section{Related Work}
\label{sec:related}

\paragraph{Vision token pruning and aggregation.}
Vision token reduction shortens the sequence by retaining informative tokens or consolidating redundant ones. Selection criteria include attention~\cite{chen2024fastv,yang2025visionzip}, feature diversity~\cite{alvar2025divprune,wen2025dart,zhang2025cdpruner}, language guidance~\cite{sun2025lvpruning}, learned importance scores~\cite{visionselector2025,song2026evocomp}, and approximation error~\cite{ma2026apet}. Learned progressive pruning further combines visual saliency with question relevance at successive decoder layers while keeping backbone weights frozen~\cite{takezoe2026learnprunerv2}. Holistic approaches allocate the token budget across spatial regions to preserve global context~\cite{zou2025holov}. Aggregation methods merge or cluster related features~\cite{bolya2023tome,shang2025prumerge,simplecluster2026}, while graph-based summarization transfers discarded evidence into retained tokens~\cite{jiang2025visa}. Video-oriented variants exploit temporal repetition, spatial structure, and cross-frame correspondence~\cite{shen2025fastvid,flashvid2025,ottvid2026,earlytom2026,aot2026}. Other approaches learn reusable codebooks for feature aggregation~\cite{once2026} or reorganize features in the frequency domain~\cite{wang2025fourier}. These methods primarily retain, combine, or transform encoder-produced visual features. VCompactor instead learns what information compact tokens should encode from the frozen VLM's internal processing and predictions.

\vspace{-.5em}
\paragraph{Learned vision token compression.}
\vspace{-.5em}
Learned bottlenecks replace token selection with trainable compact representations. ICAE compresses text into memory tokens for a frozen LLM~\cite{ge2024icae}. Adaptive pooling learns to combine visual features~\cite{ryoo2021tokenlearner}, while latent resamplers and Q-Former use a small set of queries to gather information through cross-attention~\cite{jaegle2021perceiver,alayrac2022flamingo,li2023blip2}. These modules were primarily developed to connect vision encoders with language models. Under extreme compression, however, a generic alignment bottleneck can abstract away evidence that the downstream model still needs. Prior analyses identify this loss in Q-Former-style projectors~\cite{yao2024deco}, and controlled comparisons find that such resamplers remain weaker than compactors designed explicitly for information preservation~\cite{ye2025vocolama,fcotvl2025}.

Recent methods target this problem at two different locations. Input-level compactors produce a shorter visual sequence with stronger projectors~\cite{li2025tokenpacker,li2025quecc,cai2024mqtllava,hu2024m3}, learned mappings~\cite{wang2026metacompress}, or transform-based token parameterizations~\cite{zhong2026braco}. Video compressors can also be trained jointly with the language model~\cite{li2024llamavid,ryoo2024blip3video}. Question-conditioned fusion~\cite{zhang2025llavamini} and prediction supervision with backbone adaptation~\cite{fcotvl2025,tbd2026} help recover accuracy under compression. Model-internal approaches condense context into layer-wise states or memory tokens~\cite{zhang2025activationbeacon,ye2025vocolama,shu2025videoxl,visco2026}, including hybrid semantic--appearance bottlenecks formed through attention masks~\cite{zhang2026hybridtoken}. Attention or readout matching can supervise these compressed states~\cite{ye2025vocolama,zweiger2026attentionmatching}. However, all vision tokens still pass through the language model, incurring substantial computation. VCompactor compresses an existing VLM's aligned vision representations into question-independent tokens before language-model prefill, keeping the entire VLM frozen. Supervision from its responses to uncompressed inputs teaches the new tokens to support video understanding under extreme compression.

\section{Method}
\label{sec:method}

In this section, we present VCompactor, which learns compact vision tokens to preserve visual understanding under extreme compression while keeping the VLM frozen. We start by reviewing the vision-token compression problem in \cref{sec:method:problem}, then introduce our learnable compactor in \cref{sec:method:tokenizer}. We next explain how the frozen VLM provides supervision for learning compact tokens in \cref{sec:method:train}. Finally, we describe the training procedure and how these tokens are used at inference in \cref{sec:method:infer}.

\subsection{Problem Formulation}
\label{sec:method:problem}

Given a visual input, the vision encoder and multimodal projector produce a sequence of $n$ vision tokens $X\in\mathbb{R}^{n\times d}$, where $d$ is the language-model hidden dimension. The language model processes these vision tokens together with text tokens representing a question $x_{\mathrm{text}}$ to predict an answer $y$. VCompactor replaces $X$ with a much shorter sequence:
\begingroup
\setlength{\abovedisplayskip}{6pt}
\setlength{\belowdisplayskip}{6pt}
\setlength{\belowdisplayshortskip}{3pt}
\begin{equation}
Z_m=C_\theta(X)\in\mathbb{R}^{m\times d},\qquad m\ll n,
\label{eq:compression}
\end{equation}
\endgroup
where $C_\theta$ is the compression encoder and $m$ is the output-token budget. Since compression depends only on $X$, the same compact tokens can be used for different questions about the same visual content. The uncompressed and compressed inputs yield answer distributions:
\begin{equation}
p_T(y\mid X,x_{\mathrm{text}}),\qquad p_S(y\mid Z_m,x_{\mathrm{text}}),
\label{eq:full-compact}
\end{equation}
Both distributions are produced by the same frozen VLM. We train $C_\theta$ to reduce the vision-token sequence while retaining accuracy on visual-understanding tasks.

\subsection{Vision Token Compactor}
\label{sec:method:tokenizer}

Under extreme compression, a few tokens must carry information distributed across patches and frames. Learnable queries aggregate information from the entire visual sequence~\cite{jaegle2021perceiver,li2023blip2}, allowing each output to combine content from multiple locations rather than retain a single encoder token. We use them to learn new representations under a fixed output budget.

As illustrated in \cref{fig:method}, we project $X$ to the hidden dimension of a double-stream Transformer encoder. The projected vision tokens and learnable query embeddings initialize its visual and query streams. Intermediate blocks use independent query, key, value, and feed-forward projections for the two streams, with joint self-attention over their concatenated projections, as in MM-DiT~\cite{esser2024mmdit}. Thus, query aggregation operates on visual features that are themselves updated throughout compression. Three-dimensional rotary position embeddings (3D RoPE) assign vision tokens coordinates $(t,h,w)$ and learnable queries $(t,j,0)$, where $t$ is the temporal index, $h,w$ are spatial indices, and $j$ indexes queries at $t$. These coordinates preserve positional distinctions while bidirectional attention, without a causal mask, permits interaction across patches and frames. The final block updates only queries, while visual features still supply keys and values. For $m$ output positions, the default encoder maintains $4m$ query sub-tokens. Four sub-tokens are concatenated at each output position and mapped through an embedding head to one $d$-dimensional token. This separates the encoder's query capacity from the $m$ input positions consumed by the VLM.

\vspace{-.5em}
\paragraph{Training-only decoder.}
\vspace{-.5em}
During reconstruction training, an auxiliary decoder mirrors the double-stream architecture of the encoder and reads the final query representations. We repeat a learnable mask token across the original spatiotemporal grid and assign each copy its $(t,h,w)$ coordinates. The decoder jointly processes the mask tokens and encoded query tokens using bidirectional attention, then projects the mask-token outputs to reconstruct the original visual features. The decoder is used only during training. At inference, only the encoder and embedding head are retained.

\begin{figure*}[t]
\centering
\includegraphics[width=\textwidth]{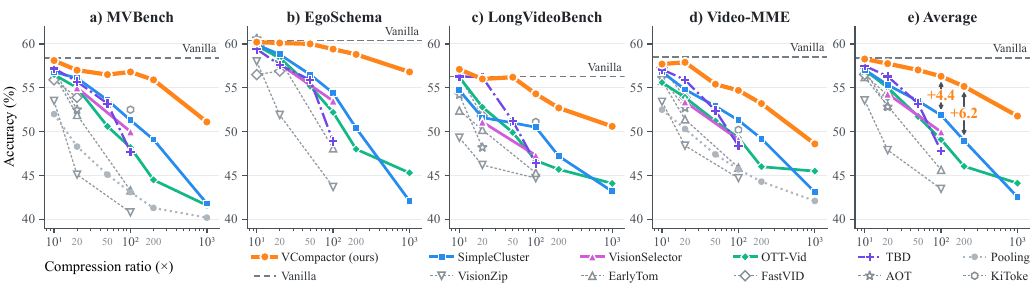}
\vspace{-1.8em}
\caption{\textbf{Benchmark performance across compression ratios on LLaVA-OneVision-7B.} VCompactor achieves substantially higher accuracy than training-free selection and aggregation methods~\cite{simplecluster2026,ottvid2026,earlytom2026,yang2025visionzip,huang2026kitoke}, the learnable token selector VisionSelector~\cite{visionselector2025}, and compression methods that fine-tune the LLM (TBD~\cite{tbd2026}). At $\sim100\times$ and $\sim200\times$ compression, it retains $96.4\%$ and $94.5\%$ of the vanilla accuracy, respectively. We report accuracy on four benchmarks (a--d)~\cite{li2024mvbench,mangalam2023egoschema,wu2024longvideobench,fu2025videomme} and their average (e). Horizontal dashed lines mark the corresponding vanilla accuracy.}
\label{fig:main_results}
\vspace{-0.8em}
\end{figure*}

\subsection{VLM-Guided Training Objectives}
\label{sec:method:train}

Since the VLM remains frozen, the compactor must learn tokens that the pretrained model can interpret in place of the original vision tokens. We therefore supervise three complementary aspects: visual reconstruction preserves input content, intermediate alignment guides the model's reading of that content, and output-distribution matching preserves its predictions. The objectives illustrated in \cref{fig:method} are combined as:
\begin{equation}
\mathcal L=
\lambda_{\rm rec}\mathcal L_{\rm rec}
+\lambda_{\rm align}\mathcal L_{\rm align}
+\lambda_{\rm KL}\mathcal L_{\rm KL}.
\label{eq:unified}
\end{equation}
We follow a staged training schedule that specifies when each objective is introduced and how the objectives are combined, as detailed in \cref{sec:method:infer}.

\vspace{-.5em}
\paragraph{Visual content preservation.}
\vspace{-.5em}
Training the compactor end-to-end with answer supervision alone provides a distant and sparse learning signal. Gradients must propagate through the entire VLM and originate from only a limited set of answer tokens. To provide direct, dense supervision, we first pretrain the encoder and decoder to reconstruct the original vision features, as shown in \cref{fig:method}~(1). We use mean-squared error (MSE) to match feature values and cosine similarity loss to align feature directions between the reconstructed and original vision features. This pretraining initializes the compactor to preserve visual content before intermediate alignment and output-distribution matching. We retain the reconstruction loss as a regularizer throughout subsequent training.

\vspace{-.5em}
\paragraph{Frozen-VLM alignment.}
\vspace{-.5em}
Reconstruction encourages compact tokens to retain visual content. We additionally align the frozen VLM's attention responses to the uncompressed and compressed visual representations, as depicted in \cref{fig:method}~(2). We sample attention query vectors $q$ from visual-token positions in the uncompressed VLM and use each vector to read both visual blocks. This provides a common basis for comparing their responses without requiring textual question--answer pairs. For each query, we match the visual readout $o(q)$, which represents the content retrieved from the visual block, and the log-mass $\ell(q)$. Matching the readout alone does not constrain the visual block's weight in full-context attention, which also depends on its attention mass relative to the remaining context~\cite{zweiger2026attentionmatching}. We define the readout and log-mass as:
\begin{equation}
o(q) = \frac{\sum_j e^{a_j}v_j}{\sum_j e^{a_j}},\qquad
\ell(q) = \log\sum_j e^{a_j},
\label{eq:visual-readout}
\end{equation}
where $j$ indexes the key--value pairs being read, $a_j$ is the attention logit between $q$ and the $j$-th key, and $v_j$ is the corresponding value vector. For the same query $q$, the sums run separately over all key--value pairs in the uncompressed and compressed blocks.

For layer-wise alignment, we use a training-only linear KV head to project the compactor's output features into compact VLM keys and values. Each reference query attends to the entire uncompressed block ($T$) and the entire compressed block ($S$). Using \cref{eq:visual-readout}, we compute their readouts and log-masses under the same query and minimize:
\begin{equation}
\mathcal{L}_{\rm align}
= \mathbb{E}\!\left[
\frac{\|o_S-o_T\|_2^2}{\|o_T\|_2^2+\epsilon}
+(\ell_S-\ell_T)^2
\right].
\label{eq:visual-align}
\end{equation}
The expectation averages over sampled reference queries, attention heads, layers, and videos, and $\epsilon$ is a small positive constant for numerical stability.

\vspace{-.5em}
\paragraph{Prediction-behavior preservation.}
\vspace{-.5em}
The learned compact tokens must enable the frozen VLM to answer questions as it would from the original visual input. We therefore supervise the VLM's output predictions. A standard approach is cross-entropy (CE) supervision on reference answers, which provides a single target token at each generation step. Such targets do not express the VLM's relative preferences over alternative tokens. We therefore distill the full next-token distributions produced from uncompressed visual inputs~\cite{hinton2015distilling}, as illustrated in \cref{fig:method}~(3). We run the same frozen VLM with the original vision tokens $X$ and the compact tokens $Z_m$, using the same question and the same preceding tokens from a reference answer. Let $p_T$ and $p_S$ denote the resulting next-token distributions under uncompressed and compressed inputs. We minimize $D_{\mathrm{KL}}(p_T\|p_S)$ over the full vocabulary and average over answer tokens to obtain $\mathcal L_{\mathrm{KL}}$.

\subsection{Training and Inference}
\label{sec:method:infer}
\label{sec:method:iface}
\label{sec:method:backbones}

Reconstruction pretraining initializes the encoder and decoder. For LLaVA~\cite{li2024llavaonevision, zhang2024llavavideo}, intermediate alignment trains the encoder through a training-only KV head at selected middle layers. We remove this head, transfer the encoder and decoder, and initialize the embedding head to optimize $\mathcal L_{\rm KL}+\mathcal L_{\rm rec}$. The KV head provides layer-wise supervision during training, while input embeddings allow the frozen VLM to compute its own keys and values at inference. Qwen~\cite{qwenteam2026qwen36,qwenteam2026qwen38} combines self-attention with Gated DeltaNet layers. To accommodate both layer types, we align post-projection module outputs using compact input embeddings and jointly optimize all three training objectives after reconstruction pretraining. Gradients pass through the frozen VLM to the encoder and embedding head without updating VLM weights. Detailed training settings are provided in the supplementary materials.

Only the encoder and embedding head are retained in inference. They produce the compact vision tokens $Z_m$, which replace the uncompressed vision-token sequence $X$ before language-model prefill. The decoder, training-only KV head, and teacher forward pass are used only during training. $Z_m$ enters the VLM's native input interface without modifying its architecture.
Main video results use a dedicated model for each backbone and budget; a video-trained Matryoshka variant serves multiple budgets and is also evaluated on images.

\section{Experiments}
\label{sec:exp}

\begin{table}[!t]
\caption{\textbf{Accuracy comparison on video-understanding benchmarks using LLaVA-OneVision-7B.} VCompactor compresses $6{,}272$ vision tokens into $64$ compact tokens ($\sim100\times$ compression), with baselines evaluated at comparable token budgets.
Bold marks the best result among compressed methods.}
\label{tab:ov1}
\centering
\setlength{\tabcolsep}{3.0pt}
\renewcommand{\arraystretch}{1.08}
\small
\begin{tabular*}{\linewidth}{@{}@{\extracolsep{\fill}}l cccc c@{}}
\toprule
Method & MVB & Ego & LVB & VMME & Avg. \\
\midrule
Vanilla~\cite{li2024llavaonevision} & 58.4 & 60.4 & 56.3 & 58.5 & 58.4 \\
\midrule
\tokenbar{6}{budget64}{Token budget: $64$ ($\sim100\times$ compression)}
\multicolumn{6}{@{}l@{}}{\emph{Training-free}} \\
VisionZip~\cite{yang2025visionzip} & 41.6 & 43.9 & 44.6 & 45.6 & 43.9 \\
EarlyTom~\cite{earlytom2026} & 43.3 & 48.1 & 45.3 & 45.9 & 45.7 \\
OTT-Vid~\cite{ottvid2026} & 48.2 & 52.2 & 46.7 & 49.3 & 49.1 \\
KiToke~\cite{huang2026kitoke} & 52.5 & --- & 51.1 & 50.2 & --- \\
SimpleCluster~\cite{simplecluster2026} & 51.3 & 54.4 & 50.5 & 51.3 & 51.9 \\
\midrule
\multicolumn{6}{@{}l@{}}{\emph{Learned}} \\
TBD~\cite{tbd2026} & 47.7 & 48.9 & 46.4 & 48.4 & 47.8 \\
VisionSelector~\cite{visionselector2025} & 50.0 & 53.5 & 47.3 & 49.1 & 50.0 \\
\textbf{VCompactor (ours)} & \textbf{56.8} & \textbf{59.4} & \textbf{54.3} & \textbf{54.7} & \textbf{56.3} \\
\bottomrule
\end{tabular*}
\end{table}

\begin{table*}[t]
\caption{\textbf{Evaluation of image understanding across compression ratios.} All methods are evaluated on LLaVA-OneVision-7B~\cite{li2024llavaonevision}. We report POPE~\cite{li2023pope} accuracy and F1 (\%), and MME~\cite{fu2023mme} perception and cognition scores. Among compressed methods in each column, best results are bolded, and second-best results are underlined.}
\label{tab:image_results}
\centering
\footnotesize
\setlength{\tabcolsep}{2pt}
\renewcommand{\arraystretch}{1.08}
\begin{tabular*}{\textwidth}{@{}@{\extracolsep{\fill}}l rrrr rrrr rrrr rrrr@{}}
\toprule
\multirow{2}{*}{Method} & \multicolumn{4}{c}{POPE accuracy (\%)} & \multicolumn{4}{c}{POPE F1 (\%)} & \multicolumn{4}{c}{MME perception} & \multicolumn{4}{c}{MME cognition} \\
\cmidrule(lr){2-5}\cmidrule(lr){6-9}\cmidrule(lr){10-13}\cmidrule(lr){14-17}
& $100\times$ & $50\times$ & $20\times$ & $10\times$ & $100\times$ & $50\times$ & $20\times$ & $10\times$ & $100\times$ & $50\times$ & $20\times$ & $10\times$ & $100\times$ & $50\times$ & $20\times$ & $10\times$ \\
\midrule
Vanilla~\cite{li2024llavaonevision} & \multicolumn{4}{c}{89.12} & \multicolumn{4}{c}{88.31} & \multicolumn{4}{c}{1578.4} & \multicolumn{4}{c}{418.2} \\
\midrule
Pooling & 67.08 & \underline{75.96} & 82.16 & 85.21 & \underline{65.57} & \underline{74.62} & 80.82 & 84.18 & 523.9 & 639.1 & 877.6 & 1057.7 & 305.0 & 298.9 & 306.1 & 329.6 \\
FastV~\cite{chen2024fastv} & 52.71 & 59.08 & 64.66 & 67.59 & 32.32 & 40.38 & 48.62 & 54.16 & 529.7 & 570.3 & 717.8 & 842.8 & 286.8 & 274.3 & 278.9 & 290.7 \\
VisionZip~\cite{yang2025visionzip} & 64.99 & 70.94 & 76.81 & 79.39 & 54.84 & 66.18 & 73.92 & 76.28 & \underline{723.5} & 782.3 & 935.9 & 1138.8 & 292.5 & 300.4 & 301.8 & 324.3 \\
SimpleCluster~\cite{simplecluster2026} & \underline{68.02} & 75.79 & \underline{83.68} & \textbf{86.70} & 63.86 & 72.32 & \underline{82.12} & \underline{85.79} & 609.2 & 830.8 & \underline{1084.1} & \underline{1227.4} & 308.6 & 297.1 & 315.4 & \textbf{355.4} \\
VisionSelector~\cite{visionselector2025} & 67.48 & 72.90 & 76.91 & 82.27 & 55.91 & 64.71 & 71.03 & 79.09 & 722.3 & \underline{856.4} & 964.5 & 1149.1 & \textbf{326.4} & \textbf{332.5} & \underline{320.7} & 337.1 \\
\midrule
\textbf{VCompactor (ours)} & \textbf{81.11} & \textbf{83.89} & \textbf{85.63} & \underline{86.12} & \textbf{79.49} & \textbf{82.74} & \textbf{85.22} & \textbf{86.19} & \textbf{1081.4} & \textbf{1140.0} & \textbf{1346.9} & \textbf{1375.3} & \underline{326.1} & \underline{330.7} & \textbf{339.3} & \underline{340.4} \\
\bottomrule
\end{tabular*}
\end{table*}

\begin{figure*}[t]
\centering
\includegraphics[width=\textwidth]{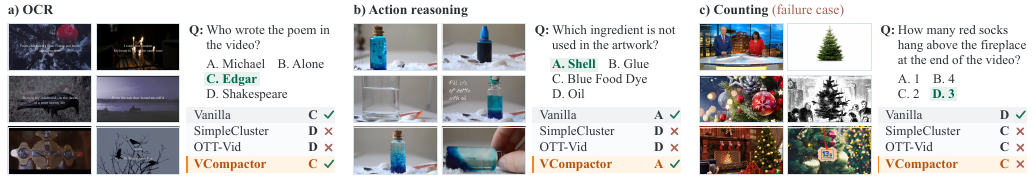}
\vspace{-1.5em}
\caption{\textbf{Qualitative comparison on OCR, action reasoning, and counting examples from Video-MME.} VCompactor, SimpleCluster~\cite{simplecluster2026}, and OTT-Vid~\cite{ottvid2026} all use a $1\%$ vision-token budget; Vanilla uses uncompressed inputs. All methods receive the same $32$ frames, with six shown per example. VCompactor answers the OCR and action-reasoning examples correctly, while SimpleCluster and OTT-Vid fail. The counting example shows fine-grained information missed by all compressed methods. Correct answers are highlighted in green.}
\label{fig:qualitative}
\vspace{-1.2em}
\end{figure*}

\subsection{Experimental Setup}
\label{sec:exp:setup}

\paragraph{Datasets and metrics.}
We use a YouTube subset of LLaVA-Video-178K~\cite{zhang2024llavavideo}, with around $80$K videos for reconstruction pretraining and $10$K videos per backbone for output-distribution matching. Each training video has four generic questions and two questions from its dataset annotations. The corresponding frozen VLM generates all answers from uncompressed inputs.

Following prior work, we mainly evaluate on MVBench~\cite{li2024mvbench}, EgoSchema~\cite{mangalam2023egoschema}, LongVideoBench~\cite{wu2024longvideobench}, and Video-MME~\cite{fu2025videomme}. These benchmarks evaluate temporal understanding, egocentric activities, retrieval of details in long videos, and perception and reasoning across diverse domains. We evaluate LongVideoBench using video-only inputs and Video-MME without subtitles. We report accuracy on each benchmark and the average across all four benchmarks. Accuracy retention is this mean divided by that of the uncompressed VLM (\emph{Vanilla}), expressed as a percentage.
To evaluate image understanding, we also report POPE~\cite{li2023pope} accuracy and F1 and MME~\cite{fu2023mme} perception and cognition scores without image-specific training.

\vspace{-.5em}
\paragraph{Implementation details.}
\vspace{-.5em}
We apply VCompactor on four frozen VLM backbones: LLaVA-OneVision-7B~\cite{li2024llavaonevision}, LLaVA-Video-7B~\cite{zhang2024llavavideo}, Qwen3.6-35B-A3B~\cite{qwenteam2026qwen36}, and Qwen3.8-27B~\cite{qwenteam2026qwen38}. LLaVA-OneVision receives $32$ frames ($6{,}272$ vision tokens); LLaVA-Video and both Qwen models receive $64$ frames, producing $10{,}816$ and $6{,}272$ vision tokens, respectively.
The default VCompactor consists of an encoder with eight double-stream Transformer blocks of hidden width $2048$ and a connector that projects query features to the VLM hidden dimension. Together, they have approximately $0.83$B parameters. More implementation details are provided in the supplementary materials.

\vspace{-.5em}
\paragraph{Baselines and comparison protocol.}
\vspace{-.5em}
Our primary comparison keeps VLM weights frozen and includes pooling, training-free token selection and aggregation~\cite{yang2025visionzip,shen2025fastvid,earlytom2026,simplecluster2026,ottvid2026,flashvid2025,huang2026kitoke}, and the learned selector VisionSelector~\cite{visionselector2025}. Our evaluations use the same backbone and sampled frames at approximately matched visual-content budgets, excluding structural embeddings. Gray open-marker curves in \cref{fig:main_results} indicate results reported in prior work. We additionally include a LoRA-adapted reproduction of TBD~\cite{tbd2026}. More comparison details and analyses are provided in the supplementary materials.

\begin{figure}[!t]
\centering
\includegraphics[width=\linewidth]{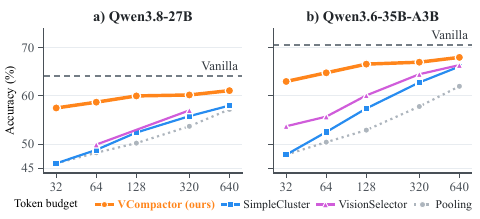}
\vspace{-1.5em}
\caption{\textbf{Performance on different Qwen architectures across token budgets.} We evaluate dense Qwen3.8-27B~\cite{qwenteam2026qwen38} and mixture-of-experts Qwen3.6-35B-A3B~\cite{qwenteam2026qwen36}, reporting average accuracy across the four video understanding benchmarks~\cite{li2024mvbench,mangalam2023egoschema,wu2024longvideobench,fu2025videomme}. Token budgets range from $32$ to $640$, corresponding to approximately $0.5\%$--$10\%$ of the original vision tokens.
VCompactor achieves higher accuracy than existing methods at matched token budgets.
}
\label{fig:qwen}
\par\medskip
\includegraphics[width=\linewidth]{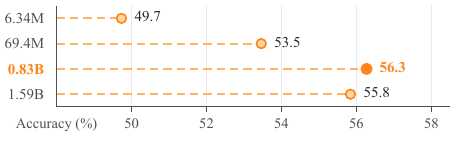}
\vspace{-1.5em}
\caption{\textbf{Compactor capacity ablation.} At the same token budget, accuracy improves as compactor size grows to approximately $0.8$B parameters, while the larger configuration offers no further improvement with the same training data and training resources.}
\label{fig:capacity}
\vspace{-1.2em}
\end{figure}

\subsection{Performance across Compression Ratios}
\label{sec:exp:main}
\label{sec:exp:ov}

\paragraph{Video understanding.}
We evaluate VCompactor across multiple compression ratios. As shown in \cref{tab:ov1}, VCompactor compresses $6{,}272$ vision tokens to $64$ on LLaVA-OneVision~\cite{li2024llavaonevision} and achieves $56.3$ average accuracy, retaining $96.4\%$ of vanilla accuracy. It outperforms SimpleCluster and VisionSelector by $4.4$ and $6.3$ points, with higher accuracy on all four benchmarks, showing that the learned compact tokens preserve more of the frozen VLM's video-understanding accuracy at comparable input budgets.

\Cref{fig:main_results} shows how VCompactor performs under tighter token budgets. Reducing the budget from $64$ to $32$ tokens ($\sim200\times$ compression) widens VCompactor's accuracy advantage over SimpleCluster~\cite{simplecluster2026} from $4.4$ to $6.2$ points, while VCompactor still retains $94.5\%$ of vanilla accuracy. We also examine whether fewer learned tokens can match the accuracy of a less aggressively compressed baseline. VCompactor reaches $57.0$ average accuracy with $128$ tokens, comparable to SimpleCluster~\cite{simplecluster2026} with approximately $640$ tokens. It therefore achieves similar accuracy with one fifth as many visual tokens.

To examine what information survives compression, \cref{fig:qualitative} presents a qualitative comparison of answers using the same frames and a $1\%$ vision-token budget. VCompactor matches Vanilla on the OCR and action reasoning cases, while SimpleCluster~\cite{simplecluster2026} and OTT-Vid~\cite{ottvid2026} answer incorrectly. The former requires retaining text, while the latter requires identifying the materials used in an activity, illustrating two kinds of visual evidence preserved by the compact tokens. The counting failure shows that fine-grained information can still be lost.

\vspace{-0.5em}
\paragraph{Image understanding.}
\vspace{-0.5em}
As shown in \cref{tab:image_results}, we also evaluate VCompactor on image understanding benchmarks to assess its effectiveness in compressing image tokens. The compactor is trained only on video data and applied directly to images without additional training.
At the smallest evaluated budget, VCompactor achieves $81.11\%$ POPE~\cite{li2023pope} accuracy versus $68.02\%$ for SimpleCluster~\cite{simplecluster2026}, and $1081.4$ MME~\cite{fu2023mme} perception points versus $723.5$ for VisionZip~\cite{yang2025visionzip}. Its MME perception advantage persists across all four budgets. These results show that VCompactor also retains information useful for image understanding, with particularly strong gains at the smallest budget.

\subsection{Evaluation Across VLMs}
\label{sec:exp:xbb}

To assess VCompactor across different model architectures and sizes, we further train and evaluate it on mixture-of-experts Qwen3.6-35B-A3B~\cite{qwenteam2026qwen36} and dense Qwen3.8-27B~\cite{qwenteam2026qwen38}. With a compactor trained for each backbone, VCompactor outperforms pooling, SimpleCluster, and VisionSelector in all available comparisons, as shown in \cref{fig:qwen}. At $1\%$, it retains $91.7\%$ and $91.6\%$ of the respective vanilla accuracies. These results show that VCompactor generalizes well to larger VLMs with both dense and mixture-of-experts architectures.

To assess its effectiveness on longer visual sequences, we also evaluate VCompactor on LLaVA-Video~\cite{zhang2024llavavideo}. As shown in \cref{tab:lv}, VCompactor reduces $10{,}816$ vision tokens to $128$ and reaches $58.1$ average accuracy, exceeding SimpleCluster~\cite{simplecluster2026} at the same budget by $6.1$ points. At $640$ tokens, it reaches $60.1$, retaining $99.0\%$ of vanilla accuracy. These results show that VCompactor maintains its advantage over SimpleCluster~\cite{simplecluster2026} on longer visual sequences and achieves near-vanilla performance with $640$ tokens.

\begin{table}[t]
\caption{\textbf{Accuracy comparison on LLaVA-Video-7B.} We evaluate $128$- and $640$-token budgets, corresponding to approximately $85\times$ and $17\times$ compression of the original $10{,}816$ vision tokens. Bold marks the best result at each budget.}
\label{tab:lv}
\centering
\setlength{\tabcolsep}{2.5pt}
\renewcommand{\arraystretch}{1.08}
\small
\begin{tabular*}{\linewidth}{@{}@{\extracolsep{\fill}}l cccc c@{}}
\toprule
Method & MVB & Ego & LVB & VMME & Avg. \\
\midrule
Vanilla~\cite{zhang2024llavavideo} & 62.0 & 57.2 & 59.7 & 64.0 & 60.7 \\
\midrule
\tokenbar{6}{budget128}{Token budget: $128$ ($\sim85\times$ compression)}
Pooling & 43.6 & 35.6 & 46.4 & 47.2 & 43.2 \\
VisionZip~\cite{yang2025visionzip} & 43.5 & 38.5 & 45.1 & 48.9 & 44.0 \\
OTT-Vid~\cite{ottvid2026} & 51.8 & 42.7 & 48.6 & 53.4 & 49.1 \\
SimpleCluster~\cite{simplecluster2026} & 55.1 & 45.8 & 51.6 & 55.5 & 52.0 \\
\midrule
\textbf{VCompactor (ours)} & \textbf{60.3} & \textbf{55.2} & \textbf{56.6} & \textbf{60.4} & \textbf{58.1} \\
\midrule
\tokenbar{6}{budget640}{Token budget: $640$ ($\sim17\times$ compression)}
VisionZip~\cite{yang2025visionzip} & 55.2 & 52.0 & 51.9 & 56.3 & 53.8 \\
FastVID~\cite{shen2025fastvid} & 57.0 & 50.0 & 54.2 & 56.6 & 54.4 \\
OTT-Vid~\cite{ottvid2026} & 57.4 & 50.6 & 54.2 & 59.0 & 55.3 \\
SimpleCluster~\cite{simplecluster2026} & 58.9 & 50.6 & 55.5 & 59.3 & 56.1 \\
\midrule
\textbf{VCompactor (ours)} & \textbf{61.7} & \textbf{56.6} & \textbf{58.7} & \textbf{63.4} & \textbf{60.1} \\
\bottomrule
\end{tabular*}
\vspace{-1.3em}
\end{table}

\subsection{Compactor Capacity Ablations}
\label{sec:exp:capacity}

Increasing compactor capacity can improve accuracy but also raises computational cost. We therefore compare compactors of different capacities under a fixed token budget to guide our model configuration. \Cref{fig:capacity} compares encoders on frozen LLaVA-OneVision at $64$ output tokens under a shared training schedule. Increasing capacity from $6.34$M to $0.83$B parameters raises average accuracy from $49.7$ to $56.3$. The larger $1.59$B configuration achieves $55.8$ average accuracy, offering no noticeable improvement despite its higher computational cost. Based on these results, we select the eight-block encoder with $0.83$B parameters as our default configuration.

\subsection{Training Objective Ablations}
\label{sec:exp:ablation}
\label{sec:analysis}
\label{sec:analysis:obj}

\Cref{tab:objectives} compares training variants on frozen LLaVA-OneVision~\cite{li2024llavaonevision} at $64$ vision tokens.

Training from random initialization by minimizing KL divergence alone yields $54.2$ average accuracy, compared with $56.3$ for the full procedure. Removing intermediate alignment reduces accuracy to $55.6$, showing gains beyond reconstruction training. Replacing KL divergence with cross-entropy (CE) on reference answers reduces accuracy to $55.8$. Both objectives use the same questions and answer prefixes, supporting the benefit of matching the teacher's full output distributions. In the supplementary materials, we further compare the double-stream encoder with a Perceiver-style resampler~\cite{jaegle2021perceiver,alayrac2022flamingo} under different training objectives, evaluate input embeddings and KV prefixes as alternative inference interfaces, and examine layer-wise visual access to guide intermediate alignment.

\begin{table}[!t]
\caption{\textbf{Ablation of the VCompactor training strategy.} All variants use LLaVA-OneVision-7B~\cite{li2024llavaonevision} with $64$ vision tokens. Recon., Align., and Ans. denote reconstruction pretraining, intermediate alignment, and answer supervision. CE denotes cross-entropy. Bold indicates the best accuracy in each column.}
\label{tab:objectives}
\centering
\setlength{\tabcolsep}{1.0pt}
\renewcommand{\arraystretch}{1.08}
\footnotesize
\begin{tabular*}{\linewidth}{@{}@{\extracolsep{\fill}}l ccc cccc r@{}}
\toprule
\multirow{2}{*}{Variant} & \multicolumn{3}{c}{Supervision} & \multicolumn{4}{c}{Accuracy (\%)} & \multirow{2}{*}{Avg.} \\
\cmidrule(lr){2-4}\cmidrule(lr){5-8}
& Recon. & Align. & Ans. & MVB & Ego & LVB & VMME & \\
\midrule
w/o Recon.\ \& Align. & --- & --- & KL & 54.8 & 56.9 & 51.8 & 53.1 & 54.2 \\
w/o Align.\ loss & $\checkmark$ & --- & KL & 55.9 & \textbf{59.4} & 53.4 & 53.7 & 55.6 \\
w/o KL & $\checkmark$ & $\checkmark$ & CE & 56.6 & 59.3 & 52.3 & \textbf{54.9} & 55.8 \\
\midrule
\textbf{VCompactor (full)} & $\checkmark$ & $\checkmark$ & KL & \textbf{56.8} & \textbf{59.4} & \textbf{54.3} & 54.7 & \textbf{56.3} \\
\bottomrule
\end{tabular*}
\vspace{-1.0em}
\end{table}

\subsection{Inference Efficiency and Computational Cost}
\label{sec:exp:efficiency}

We measure inference costs on LLaVA-OneVision-7B~\cite{li2024llavaonevision} with $32$ frames under the same hardware and software settings across methods. \Cref{tab:efficiency} reports latency at batch size $1$, averaged over $40$ Video-MME~\cite{fu2025videomme} videos with a fixed synthetic question prompt. With a $64$-token budget ($\sim100\times$ compression), VCompactor reduces total computation from $112.5$ to $30.8$ TFLOPs and time to first token (TTFT) from $256$ to $200$ ms compared with Vanilla, including the cost of token compression.

At matched budgets, VCompactor improves over SimpleCluster~\cite{simplecluster2026} by $4.4$ accuracy points at $64$ tokens with nearly the same TTFT, and over FastVID~\cite{shen2025fastvid} by $1.2$ points at $640$ tokens with $11$ ms additional TTFT. Across budgets, VCompactor at $64$ tokens and FastVID at $640$ tokens have similar total computation and TTFT, but VCompactor reduces KV-cache memory by a factor of $4.3$ ($9.6$ vs.\ $41.1$ MiB), with only a $0.8$-point decrease in accuracy. At batch size $64$ with $256$ additional decoding steps, VCompactor at $64$ tokens uses $29.9$ GiB peak memory, compared with $96.1$ GiB for Vanilla. Detailed resource breakdowns are provided in the supplementary materials.

\begin{table}[t]
\caption{\textbf{Accuracy and inference cost at comparable compression ratios.} Acc.\ is mean accuracy across four video benchmarks. Time to first token (TTFT) and total FLOPs include vision encoding, compression, and LLM prefill. KV denotes cache size after the first token and $16$ subsequent decoding steps.}
\label{tab:efficiency}
\centering
\footnotesize
\setlength{\tabcolsep}{2pt}
\renewcommand{\arraystretch}{1.08}
\begin{tabular*}{\linewidth}{@{}@{\extracolsep{\fill}}l cccc@{}}
\toprule
Method & \shortstack{Acc.\\(\%)} & \shortstack{Total\\TFLOPs} & \shortstack{TTFT\\(ms)} & \shortstack{KV\\(MiB)} \\
\midrule
Vanilla & 58.4 & 112.5 & 256 & 349.1 \\
\midrule
\tokenbar{5}{budget64}{Token budget: $64$ ($\sim100\times$ compression)}
OTT-Vid~\cite{ottvid2026} & 49.1 & --- & 241 & 9.6 \\
SimpleCluster~\cite{simplecluster2026} & 51.9 & 23.4 & 192 & 9.5 \\
\textbf{VCompactor (ours)} & \textbf{56.3} & 30.8 & 200 & 9.6 \\
\midrule
\tokenbar{5}{budget640}{Token budget: $640$ ($\sim10\times$ compression)}
OTT-Vid~\cite{ottvid2026} & 57.2 & --- & 248 & 40.2 \\
SimpleCluster~\cite{simplecluster2026} & 57.0 & 31.1 & 257 & 40.4 \\
FastVID~\cite{shen2025fastvid} & 57.1 & 31.0 & 199 & 41.1 \\
\textbf{VCompactor (ours)} & \textbf{58.3} & 42.6 & 210 & 41.1 \\
\bottomrule
\end{tabular*}
\vspace{-0.5em}
\end{table}

\section{Conclusion}
\label{sec:conclusion}

We introduced VCompactor, a learnable compression encoder that produces compact vision tokens for frozen VLMs. VCompactor learns from the same VLM on uncompressed inputs through visual reconstruction, intermediate alignment, and output-distribution matching, preserving visual content and visual understanding. Across four VLM backbones and diverse benchmarks, VCompactor substantially outperforms selection and aggregation methods at matched token budgets, retaining up to $96.4\%$ of vanilla accuracy at approximately $100\times$ compression. Zero-shot image evaluation further demonstrates transfer beyond video inputs. These findings highlight the downstream reader as a direct source of supervision for learning what compact representations should retain.

\vspace{-.5em}
\paragraph{Limitations.}
\vspace{-.5em}
VCompactor can still lose visual details at small token budgets, and additional tokens can help preserve this information. Different tasks and questions require different levels of detail, from recognizing the overall scene to counting individual objects. Dynamically adapting the token budget to the needs of each question is therefore a promising direction for future work.

\clearpage
\onecolumn
{\centering
\Large
\textbf{\thetitle}\\
\vspace{0.5em}Supplementary Material\\
\vspace{1.0em}
\par}
\appendix
\setcounter{figure}{0}
\setcounter{table}{0}
\setcounter{equation}{0}
\renewcommand{\thefigure}{S\arabic{figure}}
\renewcommand{\thetable}{S\arabic{table}}
\renewcommand{\theequation}{S\arabic{equation}}

\newcommand{\suppcell}[2][c]{\begin{tabular}[c]{@{}#1@{}}#2\end{tabular}}

In this supplement, we provide more details about our model architecture, training, and evaluation (\cref{sec:suppl:provenance}), comparisons at different compression ratios and on longer videos (\cref{sec:suppl:comparisons}), ablations of encoder design and training objectives (\cref{sec:suppl:objectives}), and computational cost and memory usage (\cref{sec:suppl:efficiency}).

\etocdepthtag.toc{supplement}
\etocsettagdepth{main}{none}
\etocsettagdepth{supplement}{subsection}
\setcounter{tocdepth}{2}
\begingroup
\hypersetup{linkcolor=black}
\renewcommand{\baselinestretch}{1.25}\selectfont
\let\suppnumberline\numberline
\def\numberline#1\hskip -1em.~{\suppnumberline{\textcolor{cvprblue}{#1.}}}
\tableofcontents
\endgroup
\twocolumn

\section{Implementation and Evaluation Details}
\label{sec:suppl:provenance}

\subsection{Compression Encoder and Decoder}
\label{sec:suppl:tokenizer}

\begin{figure*}[t]
\centering
\includegraphics[width=0.8\textwidth]{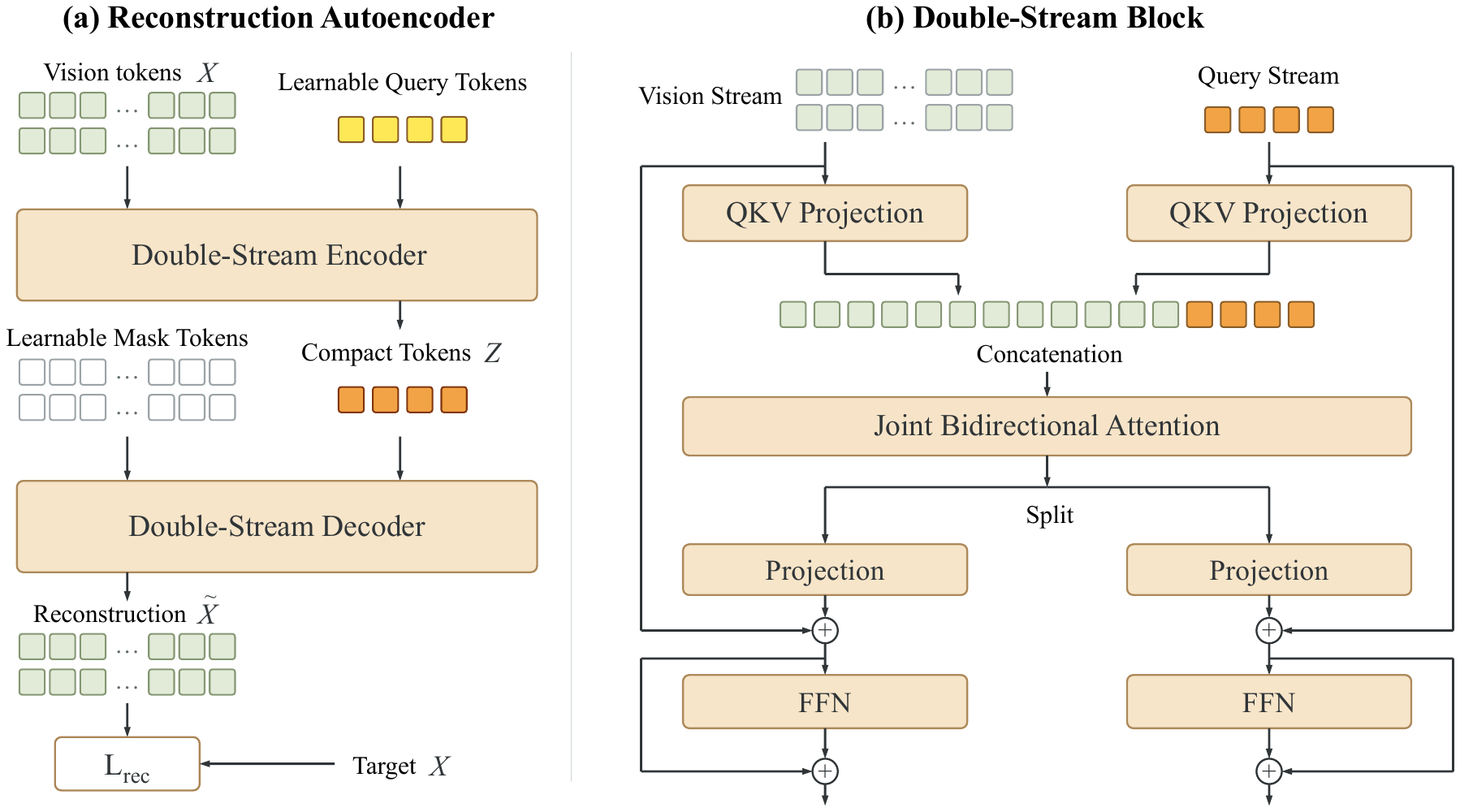}
\caption{\textbf{Reconstruction autoencoder and double-stream block.}
\textbf{(a) Reconstruction:} Learnable queries aggregate information from the original vision tokens. A training-only decoder combines the query representations with mask tokens on the original spatiotemporal grid to reconstruct the standardized vision features.
\textbf{(b) Double-stream block:} The two streams use separate projections and feed-forward networks, with joint bidirectional attention over their concatenated sequences across all frames. Attention outputs return to their respective streams for residual and feed-forward updates. Token counts are schematic.}
\label{fig:suppl:reconstruction_arch}
\end{figure*}

VCompactor replaces the vision tokens entering a frozen vision-language model (VLM) with a shorter sequence. Its input is $X\in\mathbb R^{n\times d}$, the $n$ vision tokens produced by the backbone's vision encoder and multimodal projector, where $d$ is the language-model hidden dimension. The compression encoder and embedding head map $X$ to $m$ compact vision tokens $Z_m=C_\theta(X)\in\mathbb R^{m\times d}$, with $m\ll n$. \Cref{fig:suppl:reconstruction_arch,fig:suppl:alignment_arch,fig:suppl:output_kl_arch} abbreviate $Z_m$ as $Z$.

\paragraph{Inputs and learned queries.}
The original vision tokens form a $T\times H\times W$ spatiotemporal grid, giving $n=THW$ visual-content tokens. Here $T$ is the grid size along the temporal axis, and $H,W$ are its spatial height and width. Each temporal index $t$ corresponds to one sampled frame for LLaVA or a patch spanning two sampled frames for Qwen. Thus, $64$ sampled frames give $T=64$ for LLaVA-Video and $T=32$ for Qwen. The encoder in \cref{fig:suppl:reconstruction_arch} aggregates information from this grid using four learned query sub-tokens for each compact output token, or $4m$ internal queries for an output budget of $m$ tokens. This gives the encoder more capacity without increasing the number of tokens processed by the VLM.

In the default configuration, a bank of eight learned query embeddings is repeated along the temporal axis. At each temporal index $t$, these queries produce two compact tokens, giving $8T$ query sub-tokens and $m=2T$ compact tokens in total. For example, LLaVA-OneVision uses $32$ frames, $256$ query sub-tokens, and $64$ compact tokens. LLaVA-Video and Qwen use $128$ and $64$ compact tokens, respectively, under the same allocation. \Cref{tab:suppl:backbones} summarizes the input grids, feature dimensions, and parameter counts for this configuration.

\begin{table*}[t]
\caption{\textbf{Input configurations and VCompactor parameter counts across backbones.} $T$ is the temporal grid size after temporal patching, and spatial size is height $\times$ width. Vision-token counts exclude structural tokens, and $d$ is the VLM input dimension. Parameter counts use two compact tokens at each temporal index and four encoder query sub-tokens per compact token. Encoder parameters include the embedding head. VCompactor parameters additionally include the training-only reconstruction decoder. Both counts exclude the training-only KV head and reverse projection, the frozen VLM, and EMA copies.}
\label{tab:suppl:backbones}
\centering
\small
\setlength{\tabcolsep}{4pt}
\begin{tabular*}{\textwidth}{@{}@{\extracolsep{\fill}}l c c c c c c c@{}}
\toprule
Backbone & Frames & \suppcell{Temporal\\size $T$} & \suppcell{Spatial\\size} & \suppcell{Vision\\tokens $n$} & \suppcell{VLM hidden\\dim. $d$} & \suppcell{Encoder\\params (M)} & \suppcell{VCompactor\\params (B)} \\
\midrule
LLaVA-OneVision-7B~\cite{li2024llavaonevision} & 32 & 32 & $14\times14$ & 6,272 & 3,584 & 829 & 1.628 \\
LLaVA-Video-7B~\cite{zhang2024llavavideo} & 64 & 64 & $13\times13$ & 10,816 & 3,584 & 829 & 1.628 \\
Qwen3.6-35B-A3B~\cite{qwenteam2026qwen36} & 64 & 32 & $14\times14$ & 6,272 & 2,048 & 813 & 1.609 \\
Qwen3.8-27B~\cite{qwenteam2026qwen38} & 64 & 32 & $14\times14$ & 6,272 & 5,120 & 844 & 1.647 \\
\bottomrule
\end{tabular*}
\end{table*}

\paragraph{Encoder and decoder.}
Vision tokens are standardized channelwise and linearly projected to width $2048$. They initialize the visual stream of a double-stream Transformer, while the learned query embeddings initialize its query stream. Each stream has separate attention projections and feed-forward networks. Joint bidirectional attention over both streams allows every query to aggregate information from the entire spatiotemporal grid, while also updating the visual features. Seven blocks update both streams. The eighth updates only queries, with both streams still supplying attention keys and values. RMSNorm and a linear map produce the final query representations.

All eight blocks have $16$ attention heads of dimension $128$ and SwiGLU intermediate width $5632$. They use pre-normalization, headwise query--key normalization, rotary position embeddings on attention queries and keys, and sandwich RMSNorm before each residual sum.

The four width-$2048$ query representations associated with each compact token are concatenated into an $8192$-dimensional vector. The embedding head applies RMSNorm and a linear projection to dimension $d$, followed by channelwise scale and shift to restore the original feature scale. The resulting $m$ tokens form $Z_m$. For LLaVA-OneVision, each has width $3584$.

During training, an eight-block decoder supervises visual content preservation by reconstructing the original vision features from the final encoder query representations. It mirrors the encoder's double-stream design with separate weights. One stream receives the query representations. The other starts from a single learned mask vector copied to each of the $n$ locations in the original input grid. Each copy receives the coordinates of its corresponding vision token. The final decoder block updates only the mask stream, while both streams supply attention keys and values. RMSNorm and a linear map from width $2048$ to $d$ turn the mask outputs into reconstructed features. Only the encoder and embedding head are retained at inference.

\paragraph{Position encoding.}
Inside the compactor, 3D rotary position embeddings (RoPE) distinguish tokens along the temporal, height, and width axes. An original vision token uses its grid coordinates $(t,h,w)$, where $t$ is the temporal index and $h,w$ index spatial rows and columns. The rotary dimensions for these axes are $64/32/32$, with frequency bases $2048/1024/1024$.

Queries have no fixed image-patch location, so we assign them coordinates $(t,4s+k,0)$. Here $t$ is the assigned temporal index, $s$ indexes compact output tokens at $t$ starting from zero, and $k\in\{0,1,2,3\}$ indexes the four sub-tokens for that output. The second coordinate indexes queries at the same $t$. These assignments provide positional information without restricting attention to a particular frame. For the six-token LLaVA-OneVision configuration, we instead divide the $32$ frames into six temporal groups: frame $f\in\{0,\ldots,31\}$ belongs to group $\lfloor6f/32\rfloor$. Each group has one compact output token and uses its mean frame index as the temporal coordinate for its four queries.

The frozen VLM assigns input positions separately from these compactor coordinates. For LLaVA, compact vision tokens occupy consecutive positions in the shortened input sequence. Qwen updates its video placeholders and visual grid for the compact sequence while preserving timestamps and vision delimiters, then computes positions with its native M-RoPE. Neither path modifies the pretrained VLM architecture.

\subsection{Learning Objectives}
\label{sec:suppl:losses}

Training uses three objectives: visual reconstruction preserves input content, intermediate alignment matches the frozen VLM's internal responses, and output-distribution matching preserves its answer predictions. Below we specify each objective, including normalization, sampling, and averaging conventions. For VLM-based supervision, the teacher uses the original vision tokens and the student uses the compact representation. Both share the same frozen VLM weights. The intermediate alignment targets differ between LLaVA and Qwen.

\paragraph{Visual reconstruction.}
Let $\tilde X$ denote the decoder reconstruction from the final encoder query representations during pretraining. The reconstruction branch in output-distribution matching also reads these representations directly. Vision tokens $X$ are standardized for reconstruction, with target features $\hat X=(X-\mu)/\sigma$,
\begin{equation}
\mathcal L_{\rm rec}=\operatorname{MSE}(\tilde X,\hat X)
+\frac1n\sum_{j=1}^{n}[1-\cos(\tilde x_j,\hat x_j)].
\label{eq:rec}
\end{equation}
Here $\mu$ and $\sigma$ are channelwise feature means and standard deviations, and $\tilde x_j$ and $\hat x_j$ are the $j$-th rows of $\tilde X$ and $\hat X$. MSE is averaged over tokens and channels, while cosine distance is averaged over vision-token positions, using $10^{-8}$ for numerical stability. LLaVA-OneVision estimates feature moments from $64$ videos and adds $10^{-4}$ to the standard deviation. For LLaVA-Video and Qwen, feature statistics are computed on demand across distributed workers, with variance clamped to a minimum of $10^{-8}$. During LLaVA alignment, reconstruction instead passes through the training-only KV head and reverse projection, so the KV representation must also retain reconstructible content.

\begin{figure*}[tp]
\centering
\includegraphics[width=0.8\textwidth]{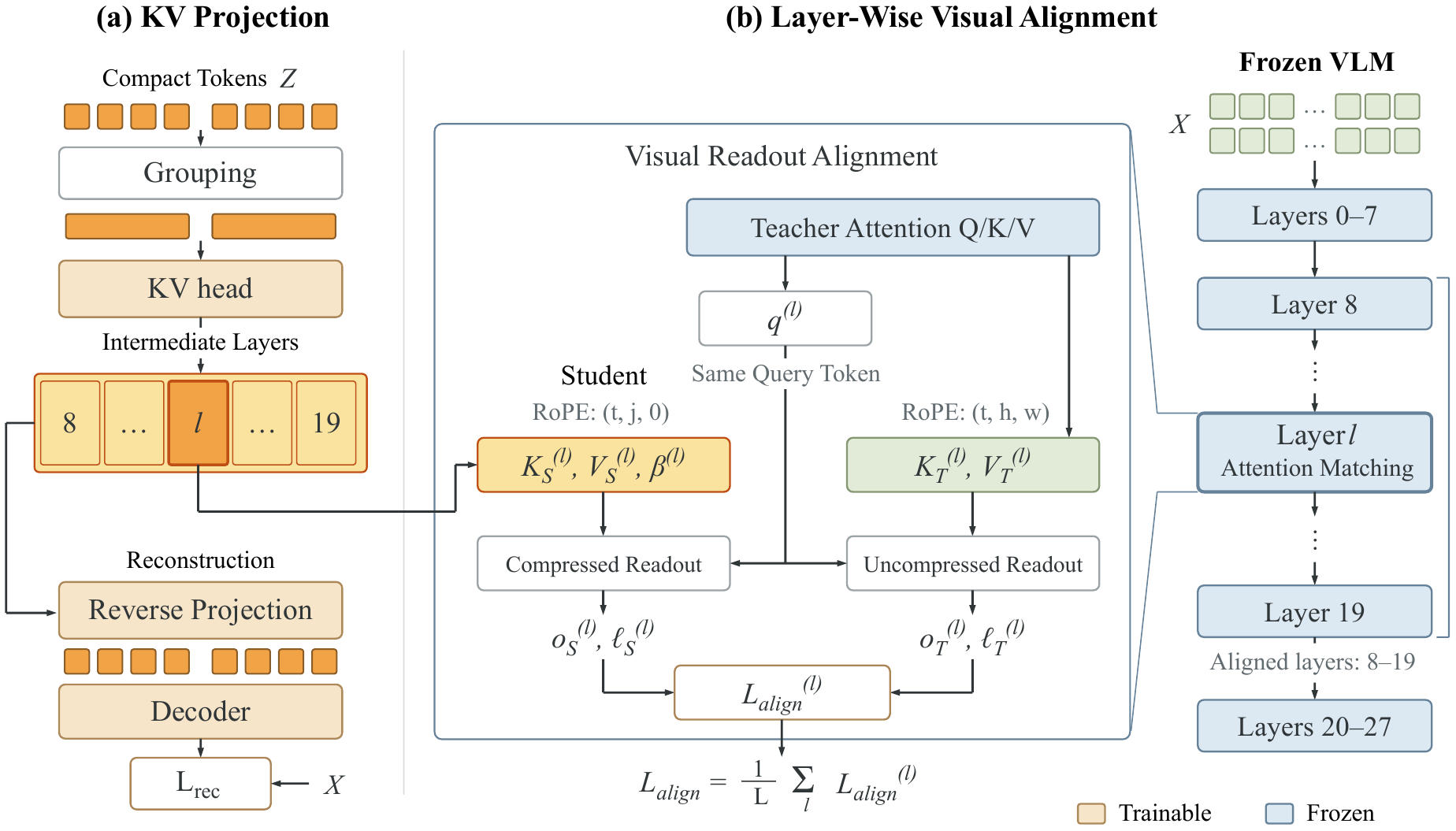}
\caption{\textbf{Intermediate alignment for LLaVA.}
\textbf{(a) KV projection:} A training-only KV head maps grouped query representations to compact keys, values, and logit biases. A reverse projection maps this KV representation back to the decoder input for reconstruction.
\textbf{(b) Alignment:} At layer $l$, the same teacher attention query $q^{(l)}$ attends to the original and compact visual KV blocks. We match the visual readout $o^{(l)}$ (the attention-weighted value vector) and log-mass $\ell^{(l)}$ (the log of the summed unnormalized attention weights) over layers $8$--$19$, using fixed teacher targets. Queries are sampled from the teacher's vision-token positions, without question--answer pairs.}
\label{fig:suppl:alignment_arch}
\end{figure*}

\paragraph{Intermediate alignment.}
\Cref{fig:suppl:alignment_arch} details the temporary LLaVA KV interface and its reconstruction branch. The KV head applies RMSNorm and a linear map to each group of four query representations, producing a $12336=12\times4\times(128+128+1)$-dimensional representation containing normalized keys, values, and logit biases for $12$ target layers with $4$ KV heads of dimension $128$ each. A reverse linear projection maps this representation back to query features for the decoder.
For LLaVA, we align attention responses at layers $8$--$19$. Given an attention query vector $q$, a visual KV block produces the readout $o(q)=\sum_j e^{a_j}v_j/\sum_j e^{a_j}$ and log-mass $\ell(q)=\log\sum_j e^{a_j}$, where $a_j$ is the attention logit for visual key $j$ and $v_j$ is its value vector. The readout measures retrieved content, and the log-mass measures the block's total unnormalized attention weight. We evaluate both quantities on the original ($T$) and compact ($S$) visual blocks using the same $q$. Omitting the argument $q$ for brevity, we minimize
\begin{equation}
\mathcal L_{\rm align}=\mathbb E\!\left[
\frac{\|o_S-o_T\|_2^2}{\|o_T\|_2^2+\epsilon}
+(\ell_S-\ell_T)^2
\right],
\label{eq:suppl:kv-align}
\end{equation}
with $\epsilon=10^{-6}$. For each video, we sample $1{,}024$ reference attention queries from the teacher's vision-token positions. These are VLM attention vectors, distinct from the compactor's learned query sub-tokens. The reference forward pass retains the fixed input prefix preceding the vision tokens but does not include a question or answer. The expectation averages over attention heads and sampled queries, then equally over layers and videos. Each reference query attends to the entire visual block without a causal mask. The block excludes text and padding.

Teacher logit biases are zero, while the compact KV head predicts an additive bias $\beta$ for each key. Channelwise scale and shift restore keys and values using the frozen VLM's pre-RoPE statistics. Only compact keys then receive RoPE at frame-center positions, while values and logit biases are unchanged. The KV projection is initialized with a random matrix scaled to produce unit-scale outputs. The reverse projection is initialized with its approximate pseudoinverse.

\paragraph{Alignment for hybrid backbones.}
Qwen~\cite{qwenteam2026qwen36,qwenteam2026qwen38} combines attention and Gated DeltaNet layers. The visual readout and log-mass above describe attention over a visual KV block, whereas Gated DeltaNet uses a different sequence-mixing operation. We therefore use the outputs after each module's output projection as a common alignment target across both layer types. These outputs have the language model's hidden dimension. This module-output loss replaces the KV readout/log-mass loss for Qwen and supervises all language-model layers.

The teacher and student are two forward passes of the same frozen VLM. The teacher receives the original vision tokens $X$, and the student receives the compact vision tokens $Z_m$ through the VLM's input interface. Both passes use the same question and teacher-forced answer tokens. For each answer token, we compare the module outputs at the positions used to predict that token, so both outputs are conditioned on the same preceding answer prefix. Correspondence is defined by the answer token being predicted, rather than by the absolute sequence index, which can differ because the visual prefixes have different lengths. This formulation requires question--answer pairs and does not sample reference queries from vision-token positions.

Let $\mathcal A$ collect the valid answer-prediction positions across the question--answer sequences for a video, and let $h^T_{l,r}$ and $h^S_{l,r}$ denote the teacher and student module outputs at layer $l$ and matched position $r$. The alignment objective is
\begin{equation}
\mathcal L_{\rm align}=\frac1L\sum_{l=1}^L\frac1R\sum_{r\in\mathcal A}
\frac{\|h^S_{l,r}-h^T_{l,r}\|_2^2}{\|h^T_{l,r}\|_2^2+\epsilon}.
\label{eq:mix}
\end{equation}
Here $L$ is the number of language-model layers, $R=|\mathcal A|$ is the total number of valid answer-prediction positions, and $\epsilon=10^{-6}$. The squared error and reference norm are summed over hidden dimensions and computed in FP32. We average over valid positions within each layer and then equally over layers, excluding padding and positions that do not predict answer tokens. Thus, longer answers contribute more positions to this objective. When question--answer sequences are split into microbatches, each chunk uses the same total $R$, preserving the loss and gradients of the unsplit computation.

Teacher outputs are computed without gradients. Gradients from the student outputs pass through the frozen VLM to the compactor encoder and embedding head, while VLM parameters remain fixed. Qwen does not use the training-only KV head for this alignment. After reconstruction pretraining, the module-output loss is optimized jointly with reconstruction and output-distribution matching under the schedule in \cref{sec:suppl:training}.

\begin{figure*}[tp]
\centering
\includegraphics[width=0.8\textwidth]{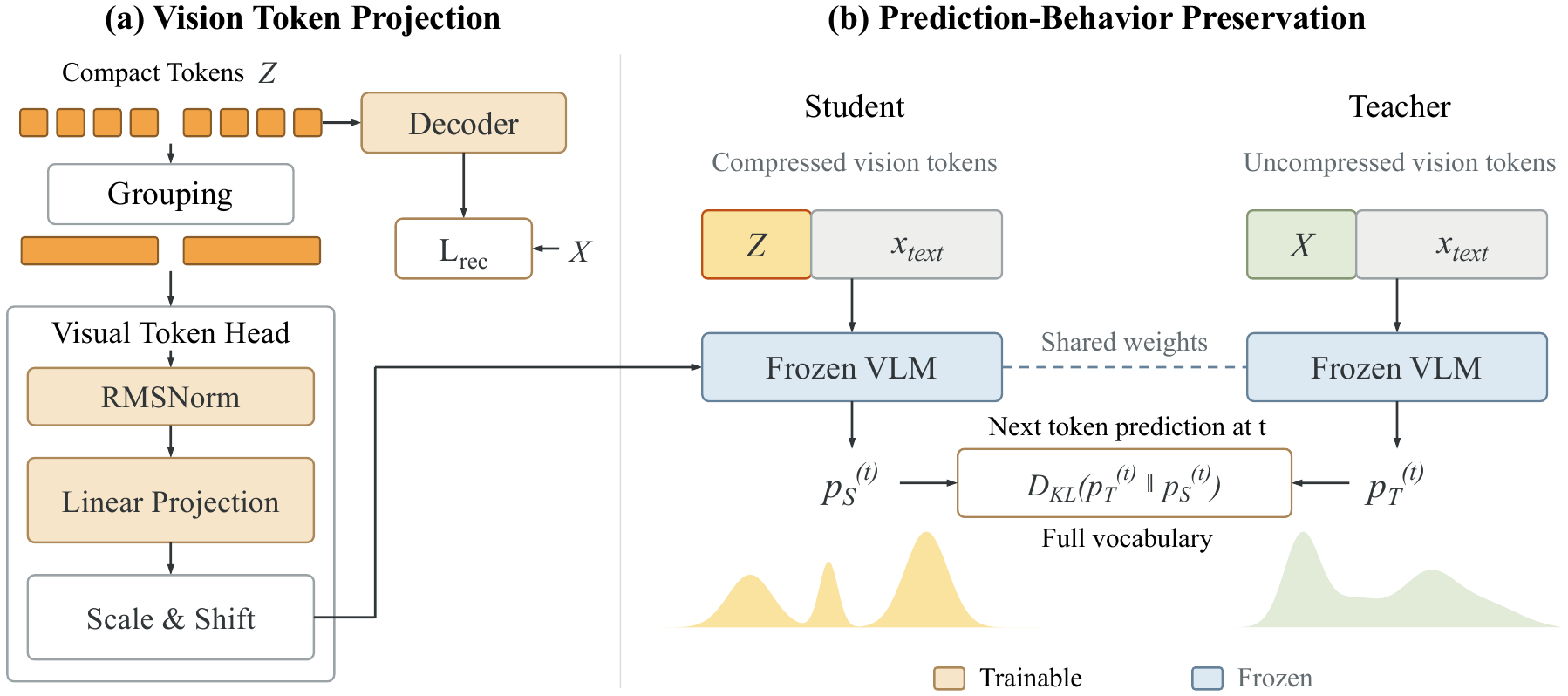}
\caption{\textbf{Compact vision tokens and output-distribution matching.}
\textbf{(a) Token projection:} Query sub-tokens are concatenated along the channel dimension and projected to the VLM input dimension. The reconstruction branch reads the encoder query representations directly.
\textbf{(b) Distribution matching:} The frozen VLM receives original or compact vision tokens under the same question and teacher-forced answer prefix. Full-vocabulary KL divergence matches predictions for each next answer token. Fixed teacher targets supervise the compactor and embedding head through the student forward pass. The dashed link indicates shared VLM weights. The answer prefix is omitted, and the distribution curves are schematic.}
\label{fig:suppl:output_kl_arch}
\end{figure*}

\paragraph{Output-distribution matching.}
\Cref{fig:suppl:output_kl_arch} shows vision token projection, teacher--student paths, and the direct reconstruction regularizer used in this phase.
The teacher and student use the same question and teacher-forced answer prefix, receiving original vision tokens $X$ and compact vision tokens $Z_m$, respectively. At temperature $1$,
\begin{equation}
\mathcal L_{\rm KL}=\frac1J\sum_{i=1}^J\frac1{T_i}
\sum_{t=1}^{T_i}D_{\rm KL}(p_T^{i,t}\|p_S^{i,t}),
\label{eq:suppl:kl}
\end{equation}
where $J$ is the number of question--answer sequences per video and $T_i$ is the number of answer tokens in sequence $i$. The distributions $p_T^{i,t}$ and $p_S^{i,t}$ are the teacher and student next-token distributions at answer position $t$ in sequence $i$. KL divergence is computed over the full vocabulary at each answer position. We average over tokens within each answer and then equally over answers, excluding prompt and padding positions and including the recorded EOS token. Log-softmax uses FP32. Cached LLaVA teacher log-probabilities use BF16.

\subsection{Training Schedule and Initialization}
\label{sec:suppl:training}

\Cref{tab:suppl:schedule} summarizes the training phases. All backbones start with visual reconstruction pretraining. LLaVA then undergoes intermediate KV alignment, followed by output-distribution matching. At this transition, we retain the trained encoder and decoder, remove the training-only KV head and reverse projection, and initialize a new embedding head with a zero-initialized linear projection. After reconstruction pretraining, Qwen instead jointly optimizes intermediate alignment, output-distribution matching, and reconstruction through the embedding interface.

\begin{table*}[t]
\caption{\textbf{Training schedules and objectives.} We report the default iterations, learning rates (LR), warmup steps, and objective weights for each phase. The VLM remains frozen throughout training. Budget-specific initialization is described in \cref{sec:suppl:training}.}
\label{tab:suppl:schedule}
\centering
\small
\setlength{\tabcolsep}{5pt}
\begin{tabular*}{\textwidth}{@{}@{\extracolsep{\fill}}l c c c c l@{}}
\toprule
Phase & Backbone & Iterations & LR & Warmup & Objective \\
\midrule
Reconstruction pretraining & All & $\le30{,}000$ & $2\times10^{-4}$ & 1,000 & $\mathcal L_{\rm rec}$ \\
Intermediate alignment & LLaVA & 12,000 & $2\times10^{-4}$ & 500 & $\mathcal L_{\rm rec}+0.2\mathcal L_{\rm align}$ \\
Output-distribution matching & LLaVA & 5,000 & $10^{-4}$ & 100 & $\mathcal L_{\rm KL}+\mathcal L_{\rm rec}$ \\
Joint embedding training & Qwen & 10,000 & $10^{-4}$ & 100 & $\mathcal L_{\rm KL}+\mathcal L_{\rm align}+\mathcal L_{\rm rec}$ \\
\bottomrule
\end{tabular*}
\end{table*}

Training uses AdamW with weight decay $0.01$ and gradient clipping at norm $1$. Reconstruction and separate LLaVA alignment use warmup--stable--decay schedules, whereas training through input embeddings uses cosine decay after warmup. Reconstruction and separate LLaVA alignment use AdamW momentum coefficients $(0.9,0.95)$ and an exponential moving average with decay capped at $0.999$ for exported checkpoints. Training through input embeddings uses $32$ GPUs with one video per rank and six question--answer sequences per video. Qwen3.8 at the $10\%$ budget splits these sequences into two microbatches. The default LLaVA-OneVision $1\%$ reconstruction run uses $30$k updates, with $10$k at global video batch size $32$, followed by $20$k at $128$.

The main accuracy results use a separate model per backbone and budget. On LLaVA-OneVision, the $0.5\%$ model uses $22$k reconstruction updates. The $2\%$ and $5\%$ models expand the query bank of the aligned $1\%$ model. The $10\%$ model starts from the aligned $5\%$ model. The six-token model starts from the aligned $0.5\%$ model and uses six temporal groups. Each receives subsequent alignment and output-distribution matching at its target budget. LLaVA-Video likewise expands its lower-budget query bank for the $640$-token model. Qwen uses a $30$k reconstruction cap and a $10$k joint-training checkpoint for each budget.

\subsection{Training Data and Teacher Answers}
\label{sec:suppl:data}

Reconstruction uses the under-$30$-second YouTube subset of LLaVA-Video-178K~\cite{zhang2024llavavideo}. Of $79{,}345$ videos, $256$ are reserved for reconstruction validation, leaving $79{,}089$ training videos. The same split is used for the separate LLaVA alignment stage. Output-distribution matching uses approximately $10$K videos per backbone, with answers generated by the corresponding frozen teacher. Qwen's joint alignment and output-distribution matching use the same question--answer data.

Each video supplies four generic questions and two questions associated with the training video in the dataset. The generic questions cover temporal description, entities and actions, beginning/middle/end, and interactions and causes. All six answers are generated by the corresponding frozen teacher, rather than copied from dataset answer labels. The four generic generation caps are $320/192/192/192$ tokens. Dataset questions use a $128$-token cap. Generation is greedy, and Qwen disables thinking and sampling. We use the following generic prompts.
\begin{enumerate}
\item Describe this video in detail, in temporal order.
\item List the people, animals and objects in the video and what each of them does.
\item What happens at the beginning, in the middle and at the end of the video?
\item Describe how the people or animals in the video interact with each other or with objects, and why.
\end{enumerate}

The $256$-video split validates reconstruction and separate LLaVA alignment. The readout measurements in \cref{sec:suppl:diagnostics} use alignment checkpoints before answer-based training.

\subsection{Evaluation Protocol}
\label{sec:suppl:eval}

\paragraph{Inputs and token accounting.}
LLaVA-OneVision samples $32$ frames and uses stride-$2$ bilinear pooling to obtain $14\times14$ vision tokens per frame. LLaVA-Video samples $64$ frames and uses average pooling to obtain $13\times13$ tokens per frame. Qwen samples $64$ frames, with $196$ tokens per two-frame temporal patch. Reported compression ratios count visual-content embeddings, excluding text, timestamps, delimiters, and structural tokens.

\paragraph{Benchmarks and decoding.}
We evaluate all $4{,}000$ MVBench~\cite{li2024mvbench} questions, averaging its $20$ tasks; the full $5{,}031$-question EgoSchema~\cite{mangalam2023egoschema} set with official-server scoring; $1{,}337$ video-only LongVideoBench~\cite{wu2024longvideobench} validation questions; and $2{,}700$ Video-MME~\cite{fu2025videomme} questions without subtitles. Accuracy is averaged equally across these four benchmarks. Retention is relative to the corresponding Vanilla average, using unrounded scores.

We use the official backbone implementations for LLaVA-OneVision, LLaVA-Video, and Qwen, with backbone configurations summarized in \cref{tab:suppl:backbones}. For our evaluations, we use lmms-eval with greedy generation and maximum output lengths of $16/16/32/16$ tokens for MVB/Ego/LVB/VMME. Thinking is disabled for Qwen models. In our Qwen3.8 evaluations, the first generated token is restricted to A--E for all compared methods. Our reproduced comparisons share the backbone and sampled visual inputs, with approximately matched vision-token budgets.

\setcounter{topnumber}{1}
\begin{table}[t]
\caption{\textbf{Accuracy comparison on LLaVA-OneVision-7B.} Methods retain approximately $320$ vision tokens ($\sim20\times$ compression). TBD is our LoRA reproduction. EarlyTom and AOT scores are taken from their papers. Bold marks the best result among compressed methods.}
\label{tab:ov5}
\centering
\setlength{\tabcolsep}{3.0pt}
\renewcommand{\arraystretch}{1.08}
\small
\begin{tabular*}{\linewidth}{@{}@{\extracolsep{\fill}}l cccc c@{}}
\toprule
Method & MVB & Ego & LVB & VMME & Avg. \\
\midrule
Vanilla~\cite{li2024llavaonevision} & 58.4 & 60.4 & 56.3 & 58.5 & 58.4 \\
\midrule
\tokenbar{6}{budget320}{Token budget: $320$ ($\sim20\times$ compression)}
\multicolumn{6}{@{}l@{}}{\emph{Training-free}} \\
SimpleCluster~\cite{simplecluster2026} & 56.1 & 58.8 & 51.6 & 54.8 & 55.3 \\
OTT-Vid~\cite{ottvid2026} & 55.0 & 58.4 & 52.8 & 53.9 & 55.0 \\
EarlyTom~\cite{earlytom2026} & 51.9 & 58.2 & 50.2 & 51.4 & 52.9 \\
AOT~\cite{aot2026} & 52.5 & 57.9 & 48.2 & 52.7 & 52.8 \\
VisionZip~\cite{yang2025visionzip} & 51.9 & 56.8 & 49.6 & 52.9 & 52.8 \\
FastVID~\cite{shen2025fastvid} & 54.7 & 57.7 & 52.4 & 54.7 & 54.9 \\
\midrule
\multicolumn{6}{@{}l@{}}{\emph{Learned}} \\
TBD~\cite{tbd2026} & 55.7 & 57.6 & \textbf{56.2} & 55.9 & 56.3 \\
VisionSelector~\cite{visionselector2025} & 55.0 & 57.7 & 51.1 & 53.4 & 54.3 \\
\textbf{VCompactor (ours)} & \textbf{57.0} & \textbf{60.1} & 56.0 & \textbf{57.9} & \textbf{57.8} \\
\bottomrule
\end{tabular*}
\end{table}

\begin{table}[t]
\captionsetup{type=figure}
\centering
\includegraphics[width=\linewidth]{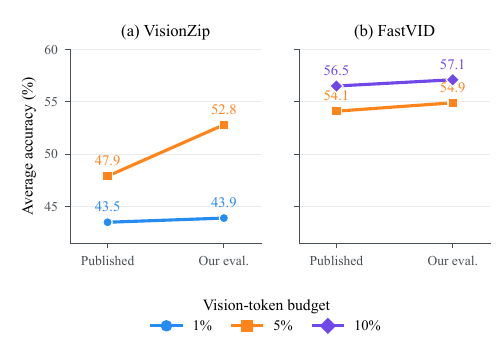}
\caption{\textbf{Published results and our evaluations on LLaVA-OneVision-7B.} We compare average accuracy across four video-understanding benchmarks for VisionZip~\cite{yang2025visionzip} and FastVID~\cite{shen2025fastvid}, using the evaluation settings in \cref{sec:suppl:eval}. Colors and marker shapes indicate token budgets. Each line connects the published score and our evaluated score for the same method and budget.}
\label{fig:suppl:baseline_eval}
\end{table}

\subsection{Baseline Implementations}
\label{sec:suppl:baseline:scope}

The primary comparison keeps VLM weights frozen and compares compression methods at approximately matched vision-token budgets. Results taken from prior papers are identified separately from our evaluations. On LLaVA-OneVision, our VisionZip~\cite{yang2025visionzip} implementation uses pooling-head scoring and original positions. On LLaVA-Video, it uses pooling-head scoring and compact positions. FastVID~\cite{shen2025fastvid} requires at least three retained tokens per frame and is evaluated from $2\%$ on LLaVA-OneVision. FlashVID~\cite{flashvid2025} uses a tree-based merging front end and further reduces tokens after language-model layer $20$. Its layer-dependent prefix lengths are included in the resource accounting. Its released patch does not support LLaVA-Video. KiToke~\cite{huang2026kitoke} has no reported EgoSchema score, so we do not assign it a four-benchmark average.

VisionSelector~\cite{visionselector2025} learns query/key scoring projections using answer cross-entropy and scheduled soft-mask/hard-Top-$K$ binary cross-entropy, then uses hard selection at evaluation. Its scorer dimension is $1024$, with $7.342/4.196/10.488$M trainable parameters for LLaVA/Qwen3.6/Qwen3.8. Training uses $5$k cumulative updates, global video batch $32$, learning rate $5\times10^{-5}$, zero weight decay, $100$ warmup updates, and cosine decay. It samples one question--answer sequence per video per update. Qwen3.6 at $0.5\%$ uses the $1\%$-trained selector. Qwen3.8 is evaluated at $64$ and $320$ tokens. LLaVA-OneVision at $5\%$ uses a budget-matched selector.

VCompactor and the Perceiver resampler~\cite{jaegle2021perceiver,alayrac2022flamingo} use six answers per video per update. \Cref{sec:suppl:objectives} describes the encoder and training ablations.

Our TBD reproduction~\cite{tbd2026} uses FlashVID compression~\cite{flashvid2025}, the same question--answer training data as VCompactor, and LoRA on the LLM with rank $16$ and alpha $32$. The vision tower and multimodal projector remain frozen. Training uses a temperature of $2$, includes the margin term, and applies a teacher-confidence threshold of $0.5$. The nominal budget refers to FlashVID's front-end compression. Resource accounting includes the additional token reduction after language-model layer $20$.

Related approaches address different inference or evaluation settings. HTC-VLM~\cite{zhang2026hybridtoken} forms its bottleneck inside the LLM and fine-tunes the language model. Braco~\cite{zhong2026braco} trains the projector and language model for each budget. LearnPrunerV2~\cite{takezoe2026learnprunerv2} freezes backbone weights but inserts question-conditioned pruning modules into decoder layers. Their published results primarily use image tasks and different backbones. LearnPrunerV2 additionally reports eight-frame Video-LLaVA open-ended QA. PReM~\cite{prem2026} retains the original decoder visual sequence and adds memory. ONCE~\cite{once2026} uses the same benchmark suite but a different input protocol. \Cref{sec:suppl:once} presents its published results with the corresponding Vanilla reference.

\section{Additional Experimental Results}
\label{sec:suppl:comparisons}

The following comparisons test whether the main findings extend to less restrictive token budgets, longer videos, and a shared model across budgets. We report average accuracy across the four main benchmarks unless a table specifies other datasets.

\subsection{Comparisons Across Compression Ratios}

Larger token budgets allow selection and aggregation methods to retain more visual information. \Cref{tab:ov5} therefore examines whether learned compact tokens remain useful at $320$ output positions. VCompactor reaches $57.8$ average accuracy, compared with $55.3$ for SimpleCluster~\cite{simplecluster2026} and $54.3$ for VisionSelector~\cite{visionselector2025}.

\Cref{fig:suppl:baseline_eval} compares our evaluations of VisionZip~\cite{yang2025visionzip} and FastVID~\cite{shen2025fastvid} with their published scores, distinguishing published scores from our reproduced results. \Cref{tab:ov5} uses our evaluations where available and identifies EarlyTom~\cite{earlytom2026} and AOT~\cite{aot2026} as published results.

\paragraph{LLaVA-Video.}

\Cref{tab:lvcurve} compares methods on LLaVA-Video across six token budgets. The $128$-token VCompactor result reaches $58.1$, exceeding the $57.2$ of OTT-Vid~\cite{ottvid2026} at $1{,}082$ tokens. VCompactor thus achieves higher accuracy than this OTT-Vid configuration with fewer vision tokens. At $640$ tokens, VCompactor reaches $60.1$.

\begin{table}[t]
\caption{\textbf{Accuracy comparison across token budgets on LLaVA-Video-7B.} We report average accuracy across four video-understanding benchmarks. Budgets are relative to $10{,}816$ original vision tokens. Uniform frame sampling retains whole frames and therefore only supports discrete token counts. A dash denotes an unevaluated or unsupported setting.}
\label{tab:lvcurve}
\centering
\setlength{\tabcolsep}{2pt}
\scriptsize
\begin{tabular*}{\linewidth}{@{}@{\extracolsep{\fill}}l cccccc@{}}
\toprule
Method & $0.5\%$ & $1.18\%$ & $2\%$ & $4.73\%$ & $5.9\%$ & $10\%$ \\
\midrule
SimpleCluster~\cite{simplecluster2026} & 49.3 & 52.0 & 53.3 & 55.5 & 56.1 & 57.0 \\
OTT-Vid~\cite{ottvid2026} & 45.8 & 49.1 & 51.3 & 54.9 & 55.3 & 57.2 \\
FastVID~\cite{shen2025fastvid} & --- & --- & 48.6 & 53.8 & 54.4 & 56.3 \\
VisionZip~\cite{yang2025visionzip} & 42.9 & 44.0 & 48.8 & 53.3 & 53.8 & 56.3 \\
Uniform frames & --- & 45.7 & --- & 51.1 & 51.1 & 53.9 \\
Pooling & 41.6 & 43.2 & 44.2 & 47.7 & 48.6 & 49.0 \\
\textbf{VCompactor (ours)} & --- & \textbf{58.1} & --- & --- & \textbf{60.1} & --- \\
\bottomrule
\end{tabular*}
\end{table}

\subsection{Published ONCE Results}
\label{sec:suppl:once}

ONCE~\cite{once2026} reports the same four benchmarks and output counts of $32$ and $64$ tokens. Its input processing omits $2\times2$ spatial pooling, however, giving $23{,}329$ Vanilla tokens instead of our $6{,}272$. \Cref{tab:once} therefore presents each set of results with its own Vanilla reference. VCompactor retains $94.5\%/96.4\%$ of its vanilla accuracy at these output counts, compared with ONCE's reported $84.4\%/87.1\%$. These results use the same output-token counts but different input configurations and Vanilla references, so the accuracy gap cannot be attributed solely to the compression method.

\begin{table*}[t]
\caption{\textbf{Accuracy comparison with ONCE at $32$ and $64$ compact tokens.} ONCE results are from its Table~1~\cite{once2026}. VCompactor results are from our evaluations. Each group uses its own input layout and Vanilla reference. Retention is the percentage of the corresponding Vanilla average accuracy, computed from unrounded scores.}
\label{tab:once}
\centering
\small
\setlength{\tabcolsep}{4pt}
\renewcommand{\arraystretch}{1.08}
\begin{tabular*}{\textwidth}{@{}@{\extracolsep{\fill}}l r cccc rr@{}}
\toprule
Method & Tokens & MVB & Ego & LVB & VMME & Avg. & Retention \\
\midrule
Vanilla (ONCE)~\cite{once2026} & 23,329 & 55.8 & 67.0 & 55.7 & 57.4 & 59.0 & $100\%$ \\
ONCE & 32 & 47.9 & 55.2 & 47.5 & 48.4 & 49.8 & $84.4\%$ \\
ONCE & 64 & 50.6 & 57.0 & 47.6 & 50.3 & 51.4 & $87.1\%$ \\
\midrule
Vanilla (ours)~\cite{li2024llavaonevision} & 6,272 & 58.4 & 60.4 & 56.3 & 58.5 & 58.4 & $100\%$ \\
\textbf{VCompactor (ours)} & 32 & 55.9 & 58.8 & 52.7 & 53.2 & 55.2 & $94.5\%$ \\
\textbf{VCompactor (ours)} & 64 & 56.8 & 59.4 & 54.3 & 54.7 & 56.3 & $96.4\%$ \\
\bottomrule
\end{tabular*}
\end{table*}

\subsection{Long-Video Evaluation}
\label{sec:suppl:long}
\label{sec:exp:long}
\label{sec:suppl:adaptive}

\paragraph{Results on LVBench and MLVU.}
LVBench~\cite{wang2024lvbench} and MLVU~\cite{zhou2024mlvu} test whether the compact representation remains useful on additional long-video benchmarks. At $32$ frames, \cref{tab:longbench} compares Vanilla, SimpleCluster~\cite{simplecluster2026}, and VCompactor with the same sampled input. VCompactor improves over SimpleCluster by $3.8$ points on LVBench and $3.9$ on MLVU at approximately $1\%$ of the original vision tokens. To examine a setting with greater temporal coverage, we also extend the $32$-frame model by continuing training on a mixture that includes clips from $30$ seconds to $3$ minutes. Continued training uses $2$k updates at learning rate $5\times10^{-5}$ on $32$ GPUs. With $128$ frames and $256$ compact tokens, average accuracy on the four main benchmarks increases from $57.3$ before continuation to $57.7$. \Cref{tab:longbench} reports the additional LVBench and MLVU results. The continued model reaches $38.2$ on LVBench and $64.3$ on MLVU. The $128$-frame setting combines more input frames and compact tokens with continued training. The $32$-frame rows compare methods using the same inputs.

\begin{table*}[t]
\begin{minipage}[t]{\columnwidth}
\vspace{0pt}
\caption{\textbf{Accuracy on LVBench and MLVU using LLaVA-OneVision-7B.} The $32$-frame comparisons use the same sampled inputs. The $128$-frame VCompactor model is further trained on longer clips. Group headings give nominal token budgets, while the Tokens column reports actual counts.}
\label{tab:longbench}
\centering
\setlength{\tabcolsep}{3.3pt}
\small
\begin{tabular*}{\linewidth}{@{}@{\extracolsep{\fill}}l cc cc@{}}
\toprule
Method & Frames & Tokens & LVBench & MLVU \\
\midrule
Vanilla~\cite{li2024llavaonevision} & 32 & 6272 & 39.3 & 63.0 \\
\midrule
\tokenbar{5}{budget64}{Token budget: $64$ ($\sim100\times$ compression)}
SimpleCluster~\cite{simplecluster2026} & 32 & 63 & 32.1 & 55.8 \\
\textbf{VCompactor (ours)} & 32 & 64 & 35.9 & 59.7 \\
\midrule
\tokenbar{5}{budget64}{Token budget: $256$ ($\sim100\times$ compression)}
\textbf{VCompactor (ours)} & 128 & 256 & 38.2 & 64.3 \\
\bottomrule
\end{tabular*}
\end{minipage}\hfill
\begin{minipage}[t]{\columnwidth}
\vspace{0pt}

\caption{\textbf{A single encoder for multiple token budgets.} We compare the Matryoshka variant with budget-specific VCompactor models on LLaVA-OneVision-7B, reporting average accuracy across four video-understanding benchmarks. Difference is Matryoshka minus Dedicated, computed using unrounded dedicated-model scores. Sharing one encoder reduces accuracy by $0.42$ points on average.}
\label{tab:suppl:matryoshka}
\centering
\small
\setlength{\tabcolsep}{4pt}
\begin{tabular*}{\linewidth}{@{}@{\extracolsep{\fill}}c c c c@{}}
\toprule
Tokens & Matryoshka~\cite{cai2024mqtllava,hu2024m3} & Dedicated & Difference \\
\midrule
32 & 54.71 & 55.2 & $-0.45$ \\
64 & 55.76 & 56.3 & $-0.54$ \\
128 & 57.01 & 57.0 & $-0.01$ \\
320 & 57.41 & 57.8 & $-0.35$ \\
640 & 57.53 & 58.3 & $-0.73$ \\
\bottomrule
\end{tabular*}
\end{minipage}
\end{table*}

\subsection{A Single Encoder for Multiple Token Budgets}
Deploying a dedicated model for every token budget requires storing and selecting multiple encoders. We test the accuracy cost of sharing one encoder across budgets. A separate Matryoshka variant~\cite{cai2024mqtllava,hu2024m3} supports five budgets within one encoder, using $1/2/4/10/20$ output tokens per frame over $32$ frames. It is trained on $32$ GPUs for $5$k updates at learning rate $10^{-4}$. \Cref{tab:suppl:matryoshka} compares it with the budget-specific models. Accuracy increases monotonically with the budget, with an average loss of $0.42$ points relative to dedicated models. The image experiments use this video-trained model to support multiple token budgets without storing separate encoders.

\subsection{Zero-Shot Image Evaluation}
\label{sec:suppl:image}

The image experiments evaluate the video-trained Matryoshka model on LLaVA-OneVision-7B without image-specific training. POPE~\cite{li2023pope} comprises $9{,}000$ yes/no questions over $500$ COCO images. MME~\cite{fu2023mme} comprises $2{,}374$ questions over $1{,}177$ images. We report both POPE accuracy and F1, and separate MME perception and cognition scores, whose maximum scores are $2000$ and $800$.

\vspace{-0.5em}
\paragraph{Native inputs and budgets.}
\vspace{-0.5em}
All methods in the image evaluation start from native \texttt{anyres\_max\_9} image features. A base view and high-resolution crops use $27\times27$ features per crop before native unpadding and packing. Output budgets are $2$, $4$, $10$, and $20$ tokens per crop. The nominal $100\times$, $50\times$, $20\times$, and $10\times$ compression ratios correspond to the $1\%$, $2\%$, $5\%$, and $10\%$ budgets in the experiments. They refer to a pooled $14\times14$ grid, not to the native input length. Compression relative to native inputs is the mean native token count divided by the mean retained count for each dataset. Ratios are approximate because the token counts are rounded. Native inputs average $2{,}702$ tokens on POPE and $4{,}420$ on MME. Retained counts average $9.3/18.6/46.4/92.8$ and $18.9/37.9/94.7/189.4$, respectively. Structural embeddings are not part of the specified per-crop output budget.

For native-input VCompactor, the spatial RoPE grid is $27$, with coordinates scaled by $13/26$ to the training range. The trained feature-standardization statistics are unchanged. Weights are not updated. VisionSelector~\cite{visionselector2025} also uses video-trained weights: its selectors trained at nominal $1\%$ and $5\%$ are evaluated at $2/4$ and $10/20$ tokens per crop, respectively. FastV~\cite{chen2024fastv} prunes after the first two language-model layers. Its budget denotes retained visual positions after pruning, not prefill-time input compression.

\vspace{-0.5em}
\paragraph{Scoring.}
\vspace{-0.5em}
We use the official lmms-eval tasks and image prompts. For POPE, we follow LLaVA's answer-parsing convention and consider only the first sentence of each response. We classify it as negative if it contains ``No'', ``not'', or ``no'', and as positive otherwise. The same rule is applied to all methods. These image metrics are not included in the average accuracy across the four video benchmarks.

\section{Ablation Studies and Analysis}
\label{sec:suppl:objectives}
\label{sec:suppl:analysis}

The training ablations evaluate the contribution of the training recipe at $64$ tokens. Here we first examine how the compression encoder interacts with the training objectives, then detail the training ablation settings and compare input interfaces, encoder configurations, and intermediate alignment targets. Unless stated otherwise, the backbone is frozen LLaVA-OneVision-7B with $32$ frames.

\begin{table}[t]
\caption{\textbf{Comparison with Perceiver resampling under different training objectives.} We report reconstruction MSE after pretraining and average accuracy across four video-understanding benchmarks on LLaVA-OneVision-7B with $64$ compact tokens. Staged training adds reconstruction pretraining and intermediate alignment before output-distribution matching. The variant labeled ``no final rec.'' removes reconstruction regularization from the final phase. KL-only models have no reconstruction pretraining. Bold marks the lowest MSE and highest accuracy.}
\label{tab:suppl:perceiver}
\centering
\small
\setlength{\tabcolsep}{3pt}
\begin{tabular*}{\linewidth}{@{}@{\extracolsep{\fill}}l c c@{}}
\toprule
Encoder and training & Recon. MSE & Avg. \\
\midrule
Perceiver (KL only)~\cite{jaegle2021perceiver} & --- & 48.4 \\
\textbf{VCompactor (KL only)} & --- & 54.2 \\
\midrule
Perceiver (staged) & 0.72 & 43.5 \\
Perceiver (staged, no final rec.) & 0.72 & 44.1 \\
\textbf{VCompactor (full schedule)} & \textbf{0.058} & \textbf{56.3} \\
\bottomrule
\end{tabular*}
\end{table}

\begin{table}[t]
\caption{\textbf{Input embeddings vs. KV prefixes.} We report average accuracy across four video-understanding benchmarks on LLaVA-OneVision-7B. Columns specify compact-position budgets, counted per injected layer for KV prefixes. Bold marks the best accuracy at each budget. A dash denotes an unevaluated setting. Input embeddings achieve the highest accuracy at all tested budgets.}
\label{tab:suppl:inputs}
\centering
\small
\setlength{\tabcolsep}{3pt}
\begin{tabular*}{\linewidth}{@{}@{\extracolsep{\fill}}l rrr@{}}
\toprule
Compact representation & 32 & 64 & 128 \\
\midrule
\textbf{Input embeddings (VCompactor)} & \textbf{55.2} & \textbf{56.3} & \textbf{57.0} \\
KV prefix, layers $8$--$19$ & 53.5 & 55.6 & 56.5 \\
KV prefix, all $28$ layers & --- & 55.2 & --- \\
Embeddings + KV hybrid & --- & 55.7 & --- \\
\bottomrule
\end{tabular*}
\end{table}

\begin{table*}[t]
\caption{\textbf{VCompactor capacity ablation.} P1--P4 use a shared short training schedule on LLaVA-OneVision-7B with $64$ compact tokens. P3 uses the default architecture. Baselines and the full-schedule VCompactor result are listed below the separator. Inference parameters include the encoder and embedding head. Decoder-inclusive counts add the training-only reconstruction decoder. Compactor TFLOPs measure compression, while Total also includes vision encoding and LLM prefill.}
\label{tab:suppl:paramscale}
\centering
\small
\setlength{\tabcolsep}{5pt}
\begin{tabular*}{\textwidth}{@{}@{\extracolsep{\fill}}lccccccccc@{}}
\toprule
Configuration & \suppcell{Inference\\params} & \suppcell{Params incl.\\decoder} & \suppcell{Compactor\\TFLOPs} & \suppcell{Total\\TFLOPs} & MVB & Ego & LVB & VMME & Avg. \\
\midrule
P1 & 6.34M & 13.9M & 0.05 & 23.4 & 48.6 & 53.2 & 48.8 & 48.3 & 49.7 \\
P2 & 69.4M & 150M & 0.93 & 24.3 & 53.9 & 57.1 & 51.5 & 51.4 & 53.5 \\
\textbf{P3 (default)} & 828.5M & 1.63B & 7.44 & 30.8 & 56.7 & 59.9 & 53.7 & 54.8 & 56.3 \\
P4 & 1.59B & 2.82B & 13.67 & 37.1 & 56.8 & 59.5 & 52.8 & 54.3 & 55.8 \\
\midrule
VisionSelector~\cite{visionselector2025} & 7.34M & 7.34M & 0.09 & 23.5 & 50.0 & 53.5 & 47.3 & 49.1 & 50.0 \\
SimpleCluster~\cite{simplecluster2026} & 0 & --- & --- & 23.4 & 51.3 & 54.4 & 50.5 & 51.3 & 51.9 \\
\textbf{VCompactor (full schedule)} & 828.5M & 1.63B & 7.44 & 30.8 & 56.8 & 59.4 & 54.3 & 54.7 & 56.3 \\
\bottomrule
\end{tabular*}
\end{table*}

\subsection{Comparison with Perceiver Resampling}
\label{sec:suppl:perceiver}

We compare the double-stream encoder with a Perceiver resampler~\cite{jaegle2021perceiver,alayrac2022flamingo} to examine the choice of compression architecture and its interaction with the training objectives. \Cref{tab:suppl:perceiver} reports results on frozen LLaVA-OneVision-7B with $64$ compact vision tokens, using KL-only training and the staged training procedure.

The Perceiver resampler has eight blocks, hidden dimension $2048$, and $16$ attention heads. Perceiver and the double-stream encoder have $552.4$M and $828.5$M inference parameters, respectively. Both KL-only models are trained from random initialization on the same LLaVA-OneVision answer cache, with the same batch size, number of final-stage updates, and six teacher-generated answers per video per update. Perceiver uses learning rate $2\times10^{-4}$, weight decay $0.01$, $100$ warmup updates, and cosine decay. Staged models additionally receive reconstruction pretraining and intermediate alignment while retaining the same number of final-stage updates.

With KL-only training, the double-stream encoder reaches $54.2$ average accuracy, compared with $48.4$ for Perceiver. Reconstruction pretraining and intermediate alignment improve the double-stream encoder to $56.3$ under the full training procedure. For Perceiver, the staged procedure instead yields $43.5$. Removing reconstruction regularization from its final phase raises accuracy to $44.1$, still below its KL-only result. This variant uses $32$ GPUs, and both staged Perceiver variants share the reconstruction checkpoint.

The double-stream encoder also achieves lower reconstruction MSE after pretraining: $0.058$, compared with $0.72$ for Perceiver. Together, the reconstruction and downstream results support pairing the double-stream encoder with the training objectives used in VCompactor. The benefit of staged training depends on the encoder configuration in these experiments.

\subsection{Training Ablation Settings}

For the KL-only training variant, the encoder starts from random initialization, uses learning rate $2\times10^{-4}$, and has no reconstruction decoder or intermediate alignment. The full training procedure uses $10^{-4}$ in its final phase after pretraining. The comparison includes differences in initialization and pretraining exposure.

The variant without alignment loss retains the intermediate phase and its reconstruction updates while setting the matching weight to zero. This holds phase duration fixed when assessing intermediate supervision. The cross-entropy (CE) variant uses the same questions and teacher-forced answer prefixes as output-distribution matching, replacing KL divergence with cross-entropy loss on the reference answer tokens.

\subsection{Input Embeddings vs. KV Prefixes}
\label{sec:suppl:inputs}
\label{sec:analysis:iface}

We compare ordinary input embeddings, which let the frozen VLM compute its own layer-wise representations, with KV prefixes that directly supply visual keys and values at intermediate layers. At $64$ positions, input embeddings achieve $56.3$ average accuracy, versus $55.6$ for middle-layer KV prefixes and $55.7$ for an embedding--KV hybrid. \Cref{tab:suppl:inputs} extends this comparison to smaller and larger budgets. Input embeddings exceed middle-layer KV prefixes at $32$, $64$, and $128$ positions. Extending the KV prefix to all layers also fails to improve the $64$-position mean. These comparisons support the native input-embedding interface for inference at the tested budgets.

\subsection{Encoder Size and Architecture}
\label{sec:suppl:capacity}

\Cref{tab:suppl:paramscale} reports per-benchmark accuracy and analytical computation. The encoder-size and small-architecture comparisons use frozen LLaVA-OneVision, $32$ frames, $64$ output tokens, an eight-layer training decoder, and a shared short schedule comprising reconstruction for $10$k updates (global video batch $64$), alignment for $4$k (batch $128$), and output-distribution matching for $2.5$k (batch $32$), on $32$ GPUs. Learning rates follow $(2\times10^{-4},\,2\times10^{-4},\,10^{-4})\times\sqrt{2048/W}$, where $W$ is the compression encoder width. P1--P4 identify VCompactor capacity configurations, and A1--A4 identify the small-encoder architectures. A1 and P1 denote the same model. P3 uses the default architecture with a shorter training schedule. Inference parameters include the encoder and embedding head. Decoder-inclusive counts additionally include the reconstruction decoder. Counts exclude the training-only KV head and reverse projection, the frozen VLM, and EMA copies, as in \cref{tab:suppl:backbones}. FLOPs follow \cref{sec:suppl:efficiency}.

P1--P4 use width/depth/$u$/head-dimension $192/2/6/64$, $640/6/4/128$, $2048/8/4/128$, and $2560/10/4/128$, respectively. Here $u$ is the number of query sub-tokens per output, distinct from the sub-token index $k$ and the output-token budget $m$. Under the shared short schedule, average accuracy increases from $49.7$ for P1 to $56.3$ for P3. The larger P4 reaches $55.8$.

\vspace{-0.5em}
\paragraph{Small-encoder architectures.}
\vspace{-0.5em}
\label{sec:suppl:architecture}

\Cref{tab:suppl:architecture} compares VCompactor encoder architectures with approximately $6.3$--$6.7$M parameters in the encoder and embedding head under the same short schedule and learning-rate rule. Width, depth, sub-token count, and head dimension vary jointly.

\begin{table*}[t]
\caption{\textbf{Comparison of small VCompactor encoder architectures.} Configurations use approximately $6.3$--$6.7$M inference parameters and a shared short training schedule on LLaVA-OneVision-7B with $64$ compact tokens. Shape gives encoder width $W$, depth $L$, query sub-tokens per output $u$, and attention-head dimension $d_{\rm head}$. These dimensions refer to the compression encoder. Here $d$ denotes the VLM hidden dimension. Parameter definitions follow \cref{tab:suppl:paramscale}.}
\label{tab:suppl:architecture}
\centering
\small
\setlength{\tabcolsep}{6pt}
\begin{tabular*}{\textwidth}{@{}@{\extracolsep{\fill}}lcccccccc@{}}
\toprule
Configuration & \suppcell{Shape\\($W/L/u/d_{\rm head}$)} & \suppcell{Inference\\params} & \suppcell{Params incl.\\decoder} & MVB & Ego & LVB & VMME & Avg. \\
\midrule
A1 & 192/2/6/64 & 6.34M & 13.9M & 48.6 & 53.2 & 48.8 & 48.3 & 49.7 \\
A2 & 128/8/4/128 & 6.33M & 10.8M & 50.7 & 54.2 & 50.2 & 49.4 & 51.1 \\
A3 & 192/4/4/64 & 6.73M & 14.3M & 52.0 & 54.4 & 51.4 & 50.7 & 52.1 \\
A4 & 256/2/3/64 & 6.56M & 20.6M & 49.6 & 54.5 & 47.6 & 50.0 & 50.4 \\
\bottomrule
\end{tabular*}
\end{table*}

A3 reaches $52.1$ with $6.73$M inference parameters, compared with $49.7$--$51.1$ for the other small architectures. Its analytical compactor cost is $0.13$ TFLOPs and its total cost is approximately $23.5$ TFLOPs, compared with $50.0$ accuracy and $23.5$ TFLOPs for VisionSelector~\cite{visionselector2025} under its own training recipe. P2 reaches $53.5$ at $24.3$ total TFLOPs. These points illustrate lower-cost configurations between the smallest encoder and the default model.

The resource comparison for A3 and P2 uses analytical computation. Runtime and memory were not measured for these configurations.

\begin{table}[t]
\caption{\textbf{Visual readout fidelity after intermediate alignment.} We evaluate the temporary VCompactor KV representation on $200$ held-out videos at LLaVA-OneVision layers $8$--$19$, before output-distribution matching. Readout error is squared error normalized by the squared norm of the Vanilla readout, and log-mass error is the squared difference of log-masses. SimpleCluster suffixes indicate the metric used to select each variant. Lower is better. Bold marks the lowest error.}
\label{tab:readout}
\centering
\setlength{\tabcolsep}{3pt}
\renewcommand{\arraystretch}{1.08}
\footnotesize
\begin{tabular*}{\linewidth}{@{}@{\extracolsep{\fill}}l c c c@{}}
\toprule
Compression variant & Tokens & Readout & Log-mass \\
\midrule
SimpleCluster~\cite{simplecluster2026} $1\%$, readout & 63 & 1.031 & 51.7 \\
SimpleCluster $1\%$, log-mass & 63 & 1.119 & 6.13 \\
SimpleCluster $10\%$, readout & 627 & 0.488 & 6.97 \\
\midrule
\textbf{VCompactor KV $0.5\%$} & 32 & 0.251 & 0.29 \\
\textbf{VCompactor KV $1\%$} & 64 & \textbf{0.218} & \textbf{0.23} \\
\bottomrule
\end{tabular*}
\label{tab:readout:variants}
\end{table}

\begin{table}[t]
\captionsetup{type=figure}
\centering
\includegraphics[width=\linewidth,trim=29bp 0 0 0,clip]{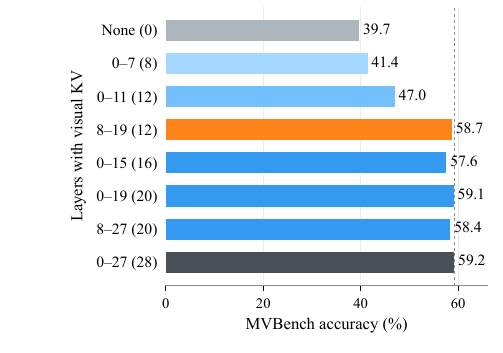}
\vspace{-2.5em}
\caption{\textbf{Layer-wise visual access in Vanilla LLaVA-OneVision.} We restrict access to uncompressed visual KV to the indicated layers and measure accuracy on a $1{,}000$-question MVBench subset. Bars are ordered by the number of layers with visual access, given in parentheses. The dashed line shows accuracy with all $28$ layers. Orange marks the range used for intermediate alignment. Layer indices start at zero, and ranges include both endpoints.}
\label{fig:suppl:layeraccess}
\end{table}

\begin{table*}[t]
\caption{\textbf{Computational cost on LLaVA-OneVision-7B.} TFLOPs are reported per $32$-frame input. Total includes compression, LLM prefill, and the shared $21.3$-TFLOP vision encoder, excluding decoding. Vision-token counts include structural tokens. FlashVID reduces $813$ tokens to $244$ after layer $20$. Paired values follow the token-budget order in each group heading. Accuracy is the four-benchmark mean. Bold marks the best result among compressed methods.}
\label{tab:eff:flops}
\centering
\small
\setlength{\tabcolsep}{4pt}
\renewcommand{\arraystretch}{1.08}
\begin{tabular*}{\textwidth}{@{}@{\extracolsep{\fill}}l c ccc c@{}}
\toprule
Method & Vision tokens & \suppcell{Compression\\(TFLOPs)} & \suppcell{LLM prefill\\(TFLOPs)} & \suppcell{Total\\(TFLOPs)} & Accuracy \\
\midrule
Vanilla~\cite{li2024llavaonevision} & 6,273 & --- & 91.2 & 112.5 & 58.4 \\
\midrule
\tokenbar{6}{budget64}{Token budget: $1\%$}
Perceiver (KL only)~\cite{jaegle2021perceiver} & 65 & 1.02 & 2.1 & 24.4 & 48.4 \\
\midrule
\tokenbar{6}{budget640}{Token budget: $10\%$}
FastVID~\cite{shen2025fastvid} & 641 & $\approx0$ & 9.7 & 31.0 & 57.1 \\
FlashVID~\cite{flashvid2025} & $813\to244$ & $\approx0$ & 9.9 & 31.2 & 57.6 \\
\midrule
\tokenbar{6}{budget64}{Token budgets: $1\%$ / $10\%$}
SimpleCluster~\cite{simplecluster2026} & $64/628$ & $0.03/0.28$ & $2.1/9.5$ & $23.4/31.1$ & $51.9/57.0$ \\
\textbf{VCompactor (ours)} & $65/641$ & $7.44/11.58$ & $2.1/9.7$ & $30.8/42.6$ & $56.3/\mathbf{58.3}$ \\
\bottomrule
\end{tabular*}
\end{table*}

\begin{table*}[t]
\caption{\textbf{GPU latency and KV-cache size on LLaVA-OneVision-7B.} We measure one $32$-frame input at a time, with latency in ms. Time to first token (TTFT) includes vision encoding, compression, and LLM prefill. Decoding time is reported separately for $16$ subsequent steps. KV is cache size in MiB after these steps. Timings exclude CPU loading, preprocessing, and transfer to the GPU. Paired values follow the token-budget order in each group heading.}
\label{tab:eff:latency}
\centering
\small
\setlength{\tabcolsep}{3.5pt}
\renewcommand{\arraystretch}{1.08}
\begin{tabular*}{\textwidth}{@{}@{\extracolsep{\fill}}l crrrc r@{}}
\toprule
Method & \suppcell{Vision\\encoder} & Compression & Prefill & TTFT & \suppcell{Decode\\(+16 steps)} & KV (MiB) \\
\midrule
Vanilla~\cite{li2024llavaonevision} & 146 & --- & 111 & 256 & 504 & 349.1 \\
\midrule
\tokenbar{7}{budget64}{Token budget: $1\%$}
VisionSelector~\cite{visionselector2025} & 145 & 2.5 & 35 & 182 & 504 & 9.6 \\
Perceiver (KL only)~\cite{jaegle2021perceiver} & 145 & 11.2 & 34 & 190 & 503 & 9.6 \\
\midrule
\tokenbar{7}{budget128}{Token budgets: $2\%$ / $10\%$}
FastVID~\cite{shen2025fastvid} & 145 & $10.1/10.2$ & $35/44$ & $190/199$ & 498 & $13.0/41.1$ \\
\midrule
\tokenbar{7}{budget64}{Token budgets: $1\%$ / $10\%$}
SimpleCluster~\cite{simplecluster2026} & 145 & $13.8/68.5$ & $34/44$ & $192/257$ & 499 & $9.5/40.4$ \\
VisionZip~\cite{yang2025visionzip} & 145 & $9.2/7.5$ & $34/43$ & $188/196$ & 498 & $9.6/41.1$ \\
OTT-Vid~\cite{ottvid2026} & 138 & $65.8/70.9$ & $37/39$ & $241/248$ & 530 & $9.6/40.2$ \\
FlashVID~\cite{flashvid2025} & 145 & $12.1/69.5$ & $41/45$ & $199/259$ & 512 & $10.3/41.6$ \\
\textbf{VCompactor (ours)} & 145 & $21.2/21.5$ & $34/44$ & $200/210$ & 502 & $9.6/41.1$ \\
\bottomrule
\end{tabular*}
\end{table*}

\begin{table*}[t]
\caption{\textbf{GPU memory usage and throughput on LLaVA-OneVision-7B.} Measurements use $32$ frames per input on a single GPU, with $256$ additional decoding steps after the first token. $B$ denotes batch size. Weights and peak memory are in GiB, and KV is in MiB per video. Throughput excludes CPU loading, preprocessing, and transfer to the GPU. Paired values follow the token-budget order in each group heading. OOM denotes out-of-memory. Dashes indicate unmeasured throughput or batch settings. FlashVID is measured only for individual requests.}
\label{tab:eff:memory}
\centering
\small
\setlength{\tabcolsep}{3.5pt}
\renewcommand{\arraystretch}{1.08}
\begin{tabular*}{\textwidth}{@{}@{\extracolsep{\fill}}l rr rrr r@{}}
\toprule
Method & \suppcell{Weights\\(GiB)} & \suppcell{KV/video\\(MiB)} & Peak $B=1$ & Peak $B=64$ & Peak $B=256$ & \suppcell{Videos/s\\($B=256$)} \\
\midrule
Vanilla~\cite{li2024llavaonevision} & 14.95 & 362 & 18.5 & 96.1 & OOM & --- \\
\midrule
\tokenbar{7}{budget64}{Token budget: $1\%$}
VisionSelector~\cite{visionselector2025} & 14.98 & 22.7 & 18.5 & 18.5 & 22.8 & 6.05 \\
Perceiver (KL only)~\cite{jaegle2021perceiver} & 17.01 & 22.7 & 20.5 & 20.6 & 24.8 & 5.96 \\
\midrule
\tokenbar{7}{budget128}{Token budgets: $2\%$ / $10\%$}
FastVID~\cite{shen2025fastvid} & 15.01 & $26.2/54.2$ & 18.5 & $18.6/24.3$ & $26.0/52.2$ & $5.79/5.54$ \\
\midrule
\tokenbar{7}{budget64}{Token budgets: $1\%$ / $10\%$}
SimpleCluster~\cite{simplecluster2026} & 14.95 & $22.6/53.5$ & 18.5 & $18.5/24.1$ & $22.7/51.5$ & $5.81/4.49$ \\
VisionZip~\cite{yang2025visionzip} & 15.01 & $22.7/54.2$ & 18.5 & $18.5/24.3$ & $22.8/52.2$ & $5.89/5.60$ \\
OTT-Vid~\cite{ottvid2026} & 14.95 & $22.7/53.4$ & 17.5 & $17.5/24.1$ & $22.7/51.4$ & $5.00/4.72$ \\
FlashVID~\cite{flashvid2025} & 14.95 & $23.4/54.8$ & 18.5 & --- & --- & --- \\
\textbf{VCompactor (ours)} & 16.55 & $22.7/54.2$ & 20.1 & $29.9/31.2$ & $30.0/53.7$ & $5.72/5.29$ \\
\bottomrule
\end{tabular*}
\end{table*}

\subsection{Analysis of Intermediate Alignment}
\label{sec:suppl:d2}
\label{sec:analysis:mech}

We examine where the uncompressed VLM uses visual information and how closely the training-stage KV bottleneck reproduces its visual readouts, motivated by prior layer-wise analyses~\cite{chen2024fastv,zhang2025llavamini}. The layer-access experiment evaluates the original VLM, while the readout experiment evaluates the temporary KV representation after intermediate alignment.

\vspace{-0.5em}
\paragraph{Layer-wise visual access.}
\vspace{-0.5em}
We restrict access to Vanilla visual KV in selected language-model layers without compressing the visual sequence. The diagnostic uses the first $50$ questions from each of the $20$ MVBench tasks, for $1{,}000$ questions in total. \Cref{fig:suppl:layeraccess} shows all tested layer ranges, using zero-based indices. Access only in the first eight layers gives $41.4$ accuracy, close to the $39.7$ obtained without video. Access in layers $8$--$19$ reaches $58.7$, compared with $59.2$ using all $28$ layers. These results show that the middle layers can use visual information effectively and motivate aligning their responses.

\vspace{-0.5em}
\paragraph{Visual readout fidelity.}
\vspace{-0.5em}
\label{sec:suppl:diagnostics}

\Cref{tab:readout:variants} measures readouts and log-masses at layers $8$--$19$ on $200$ reconstruction/alignment-validation videos. The same reference queries sampled at vision-token positions attend to the Vanilla and compressed visual blocks. Measurements use the aligned checkpoint before output-distribution matching, so these videos remain held out from the model being measured.

At $64$ compact positions, the learned bottleneck achieves relative readout error $0.218$, versus $1.031$ for SimpleCluster~\cite{simplecluster2026} at a similar budget. At $32$ positions, its error is $0.251$, below SimpleCluster's $0.488$ at $627$ tokens. \Cref{tab:readout:variants} also reports log-mass error, which measures the attention-weight component of alignment. SimpleCluster provides a training-free reference, with variants selected separately for readout or log-mass error. These held-out measurements assess how closely the learned bottleneck approximates its supervision targets.

The diagnostic checkpoint precedes output-distribution matching. Its KV readout errors characterize the temporary alignment representation. The final input embeddings are assessed through downstream accuracy and the interface comparison in \cref{tab:suppl:inputs}.

\section{Computational Cost and Memory Usage}
\label{sec:suppl:efficiency}

Reducing the VLM input sequence saves prefill computation and KV-cache storage, while producing learned tokens adds encoder cost. We measure both contributions to determine when the compact representation benefits inference. The following tables report computational cost, time to first token (TTFT), peak memory, and throughput, together with accuracy at the corresponding token budgets.

\subsection{Measurement Protocol}

Unless stated otherwise, measurements use LLaVA-OneVision-7B with $32$ frames on a single GPU, PyTorch $2.13$, Transformers $4.57.1$, and FlashAttention-2. All methods are measured on the same device. The VLM runs in FP16. VCompactor's encoder linear layers run in BF16, with normalization, embedding head, and feature statistics in FP32. Compression calls the implementation used for each method's accuracy evaluation.

The GPU timers start after CPU video loading/preprocessing and transfer to the device, and synchronize CUDA at each boundary. TTFT includes vision encoding, compression, and prefill through generation of the first token. The fixed prompt is a synthetic four-option question asking the video's main activity, rather than the video's benchmark question. Single-input measurements are averaged over $40$ Video-MME videos. Batched tests replicate one video, encode it per request, and batch VCompactor compression, prefill, and decoding where supported. The measurements capture GPU execution time and exclude CPU video loading and preprocessing.

Single-input timing uses $40$ videos after three warmup videos. Batched timing uses three timed repeats after one warmup repeat. Single-input components are means, and batch components are medians and their sums define reported aggregate times. Timing totals and components are rounded independently. Memory measurements use $3$ videos, one warmup repeat, one timed repeat, and a VCompactor compression chunk size of $16$. For resource measurements, we use fixed decoding lengths of $16$ additional steps for latency and $256$ for memory and throughput, following the first token. Peak memory includes resident weights, activations, and KV cache. Analytical FLOPs assume $95$ text tokens for LLaVA and $150$ for Qwen.

\subsection{Computation and First-Token Latency}

\Cref{tab:eff:flops} reports compression and language-model prefill costs, with the shared vision-encoding cost included in the total. Compactor FLOPs use \texttt{FlopCounterMode}, while vision-encoder and language-model costs use model configurations and actual sequence lengths. FlashVID's token reduction after layer $20$ is included. Total FLOPs are computed from unrounded component costs. At $1\%$, VCompactor uses $30.8$ TFLOPs per input, compared with $112.5$ for Vanilla. The compression encoder and embedding head add $7.44$ TFLOPs and $828.5$M parameters. The total computational cost therefore decreases by a smaller factor than the vision-token count.

Perceiver (KL only), compared with the double-stream encoder in \cref{sec:suppl:perceiver}, provides a lower-cost learned baseline. It uses $1.02$ compactor TFLOPs and $24.4$ total TFLOPs per input, compared with $7.44$ and $30.8$ for the default VCompactor. Its average accuracy is $48.4$. The resource tables report its measured latency, memory, and throughput alongside the other methods.

\Cref{tab:eff:latency} reports GPU latency. VCompactor at $1\%$ reaches the first token in $200$ ms, compared with $256$ ms for Vanilla and $192$ ms for SimpleCluster~\cite{simplecluster2026} at $1\%$. Vision encoding takes approximately $145$ ms per video for all methods, limiting the reduction in TTFT despite the much shorter vision-token sequence.

\vspace{-0.5em}
\paragraph{Accuracy and computational cost.}
\vspace{-0.5em}
\Cref{tab:eff:flops} makes the cost of the compression encoder explicit. On LLaVA-OneVision, VCompactor at $1\%$ reaches $56.3$ accuracy at $30.8$ TFLOPs, while SimpleCluster~\cite{simplecluster2026} and FlashVID~\cite{flashvid2025} at $10\%$ reach $57.0$ and $57.6$ at $31.1$ and $31.2$ TFLOPs. The main fixed-token comparison and this computation comparison address different resource constraints. VCompactor's shorter prefix also reduces KV storage, whose effect on batched inference is measured below.

\subsection{KV Cache, Peak Memory, and Throughput}

The measurements in \cref{tab:eff:memory} use $256$ additional decoding steps after the first token, compared with $16$ in \cref{tab:eff:latency}, and therefore report different KV-cache sizes. VCompactor compresses $16$ videos per chunk before batched prefill and decoding. At batch size $64$, VCompactor at $1\%$ uses $29.9$ GiB peak memory, compared with $96.1$ GiB for Vanilla. At batch size $256$, VCompactor uses $30.0$ GiB while Vanilla runs out of memory. Vanilla reaches $2.84$ videos/s at batch size $64$.

At the same $1\%$ budget and batch size $256$, VCompactor reaches $5.72$ videos/s, close to $5.81$ for SimpleCluster~\cite{simplecluster2026} and $6.05$ for VisionSelector~\cite{visionselector2025}, with average accuracy $56.3$ versus $51.9$ and $50.0$. These two baselines use $22.7$ and $22.8$ GiB peak memory. VCompactor's additional weights and compression activations raise its peak to $30.0$ GiB. Relative to $10\%$ baselines, which use approximately $51$--$54$ GiB, the shorter VCompactor input provides a smaller KV cache and lower batched peak memory. At batch size $1$, resident weights dominate and VCompactor's peak is $20.1$ GiB, versus Vanilla's $18.5$ GiB.

\subsection{Scaling to Longer Visual Contexts}

Longer visual contexts increase the prefill and storage costs that compression targets. We therefore measure the same $1\%$ budget with more frames. The absolute KV-cache savings increase with the number of input frames. At $128$ and $256$ frames, the measured Vanilla cache after prefill is $1.34$ and $2.68$ GiB, compared with approximately $17$ and $31$ MiB for VCompactor. With $256$ frames, TTFT is $1.35$ s for VCompactor versus $2.99$ s for Vanilla.

\clearpage

{
    \small
    \bibliographystyle{ieeenat_fullname}
    \bibliography{main}
}

\end{document}